\documentclass{article} %
\usepackage{iclr2027_conference,times}

\usepackage{amsmath,amsfonts,bm}

\def\eqref#1{equation~\ref{#1}}

\def\1{\bm{1}}

\def\vc{{\bm{c}}}

\def\vp{{\bm{p}}}

\def\vu{{\bm{u}}}

\def\vx{{\bm{x}}}
\def\vy{{\bm{y}}}

\DeclareMathAlphabet{\mathsfit}{\encodingdefault}{\sfdefault}{m}{sl}
\SetMathAlphabet{\mathsfit}{bold}{\encodingdefault}{\sfdefault}{bx}{n}

\usepackage{hyperref}
\hypersetup{pdftitle={Generative Modeling Beyond Pixels with Any Pretrained Vision Transformers},
  pdfauthor={Andrew Bond, Hakan \c{C}apuk, Riad Shahbazov, Sinemis Toktas, Ilkin Umut Melanlioglu, Erkut Erdem, Aykut Erdem}}
\usepackage{url}
\usepackage{bm}
\usepackage{enumitem}
\usepackage{booktabs}
\usepackage{multirow}
\usepackage{amsmath}
\usepackage{amssymb}
\usepackage{graphicx}
\usepackage{placeins}
\usepackage{xspace}
\usepackage{needspace}
\usepackage{xcolor}
\usepackage{array}

\usepackage{subcaption}

\title{\centering MIRAGE: Generative Modeling Beyond Pixels with Any Pretrained Vision Transformers}

\newcommand{\projecturl}{https://cyberiada.github.io/MIRAGE/}

\author{\parbox{\dimexpr\textwidth-2\tabcolsep\relax}{\centering\vspace{6pt}
Andrew Bond$^{1}$\thanks{Corresponding author: \texttt{andrew.bond@epfl.ch}. This work was done while the author was at Koç University.}  \quad
Hakan Çapuk$^{2}$ \quad
Riad Shahbazov$^{2}$ \quad
Sinemis Toktas$^{2}$ \\
Ilkin Umut Melanlioglu$^{2}$ \quad
Erkut Erdem$^{3}$ \quad
Aykut Erdem$^{2}$ \\[4pt]
{\normalfont
$^{1}$EPFL \qquad $^{2}$Koç University \qquad $^{3}$Hacettepe University \\[2pt]
}
}}

\newcommand{\modelname}{\mbox{MIRAGE}\xspace}

\iclrfinalcopy
\begin{document}

\maketitle
\lhead{Preprint}
\vspace{-7mm}
\begin{center}
\textbf{Project page:} \url{\projecturl}
\end{center}
\vspace{2mm}

\begin{abstract}
    Many pretrained vision transformers produce representations that can be decoded into structured outputs through their task-specific heads. For example, VGGT maps a shared representation to depth maps, camera poses, and 3D point maps. We show that these representations can themselves be generated directly, turning a pretrained transformer into a generative model whose existing frozen heads decode the generated samples. We introduce MIRAGE (Multi-modal Implicit Representation Aligned GEneration), which learns a compact latent representation of pretrained ViT features using a hybrid spherical VAE, and generates these latents with a geometry-aware diffusion transformer trained using manifold rectified flow. We further introduce self-representation alignment (self-REPA), which aligns intermediate diffusion features with the representations of the target ViT to improve generation quality. For long sequences, temporal compression and per-frame flow times allow the same model to generate clips in parallel or roll forward beyond its training window. We evaluate MIRAGE on four geometric encoders. Compared with diffusion directly in the features of PAGE-4D, Depth Anything V2, and DUSt3R, MIRAGE achieves depth-FVD within 1–6\% of the baselines using latents that are 16–64× smaller, while sampling 2× faster with 4–13× less peak memory beyond model weights. It also achieves lower depth-gradient divergences, indicating better preservation of local geometric structure. Controlled ablations show that combining spherical directions with log-normal radii improves depth-FVD over Gaussian and direction-only latents of comparable reconstruction quality. We also demonstrate applicability to DINOv2 features decoded to RGB and to audio. More broadly, MIRAGE establishes a framework for turning pretrained transformers with task heads into generative models of their own task-aware representations, enabling generation across multiple output modalities without separately modeling each one.
\end{abstract}

\section{Introduction}
\label{sec:intro}
Pretrained transformers have become general-purpose representation models, and many of them come with task heads that decode their features into structured outputs~\citep{dinov2}. VGGT~\citep{vggt}, for example, predicts depth, camera parameters, point maps, and point tracks from one shared representation. Generating such a representation directly would let a single model produce all of these outputs at once, and all of them for the same sample. Recent work has brought pretrained representations closer to the generative process. REPA aligns DiT features with pretrained semantic representations \citep{repa}, and RAEs generate directly in the features of a pretrained encoder \citep{rae}. In REPA, however, the pretrained representation only helps the model learn to produce pixels, and RAE addresses image generation on ImageNet, decoding the generated features back to pixels with a learned decoder. Neither uses the task heads that make these representations useful beyond images.

\begin{figure}[t]
\centering
\setlength{\tabcolsep}{1pt}
\renewcommand{\arraystretch}{0.5}
\setlength{\fboxsep}{0pt}
\newcommand{\tw}{0.132\linewidth}
\newcommand{\pcw}{0.165\linewidth}
\begin{tabular}{ccccccc}
\footnotesize First frame & \multicolumn{5}{c}{\footnotesize Generated depth, start to end of the clip $\longrightarrow$} & \footnotesize Points and camera \\[2pt]
  \includegraphics[width=\tw]{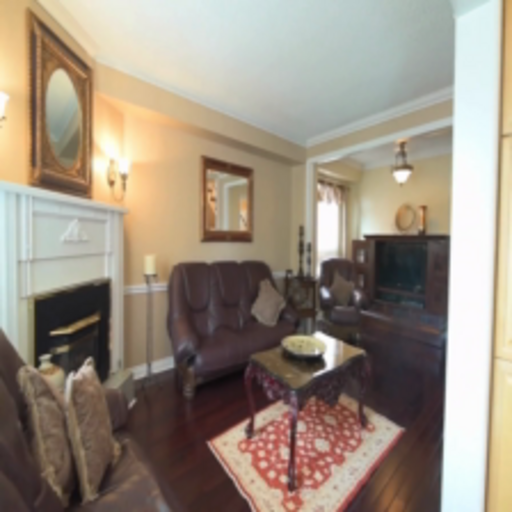} &
  \includegraphics[width=\tw]{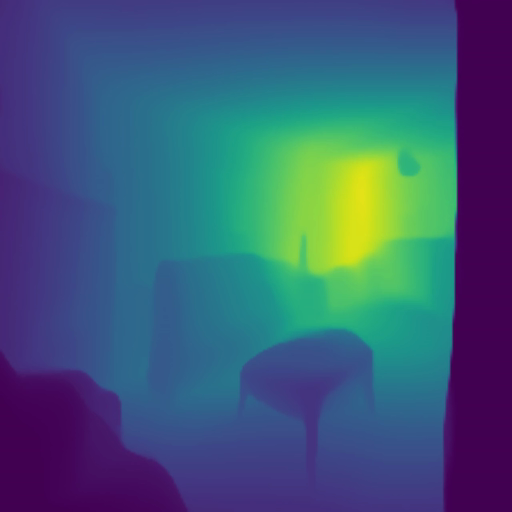} &
  \includegraphics[width=\tw]{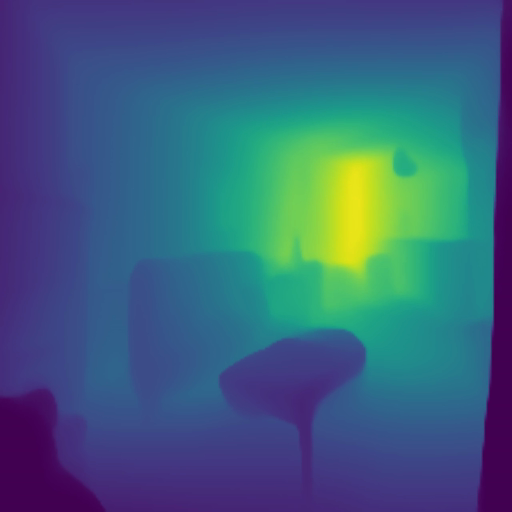} &
  \includegraphics[width=\tw]{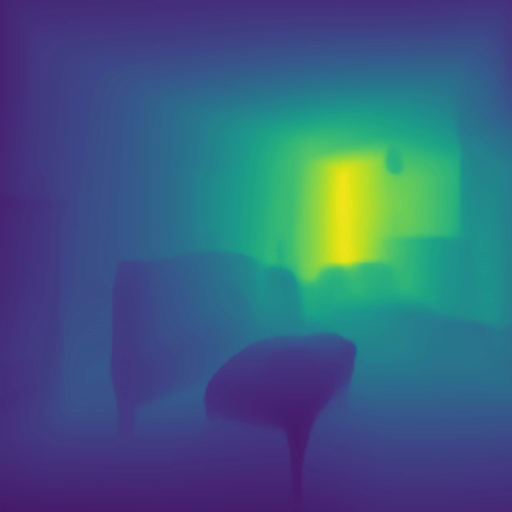} &
  \includegraphics[width=\tw]{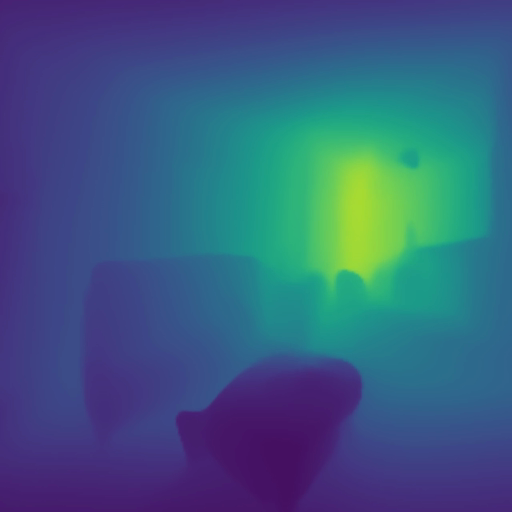} &
  \includegraphics[width=\tw]{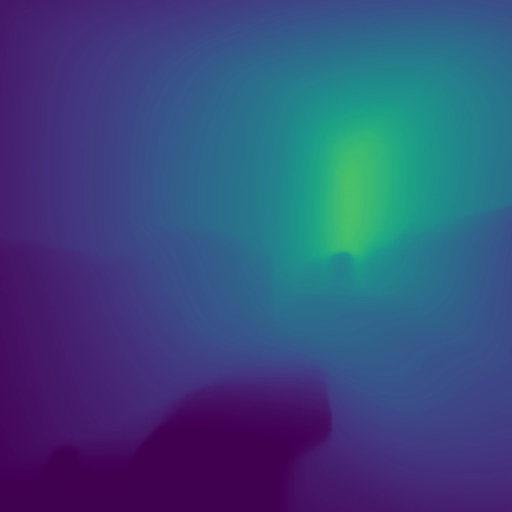} &
  \fcolorbox{black!20}{white}{\includegraphics[width=\pcw]{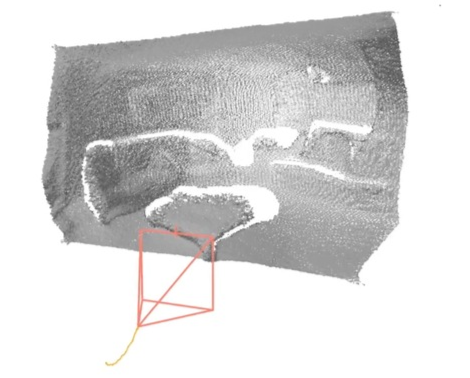}} \\[1pt]
  \multicolumn{7}{l}{\scriptsize \textbf{VGGT.} \emph{``A cozy living room with leather furniture, a fireplace, and decorative mirrors, creating a warm and inviting atmosphere.''}} \\[4pt]
  \includegraphics[width=\tw]{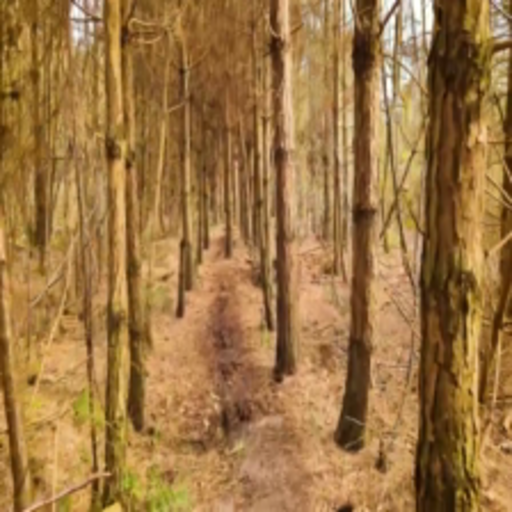} &
  \includegraphics[width=\tw]{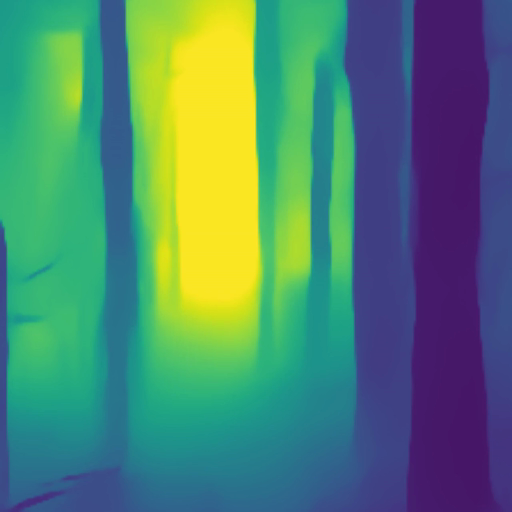} &
  \includegraphics[width=\tw]{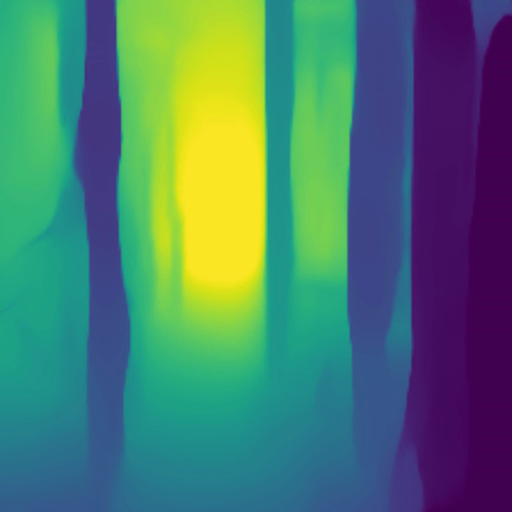} &
  \includegraphics[width=\tw]{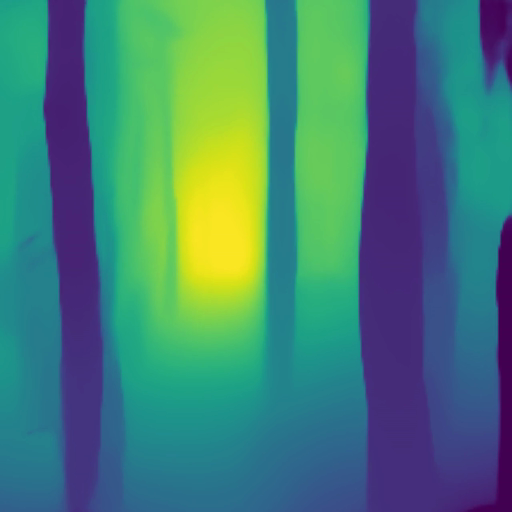} &
  \includegraphics[width=\tw]{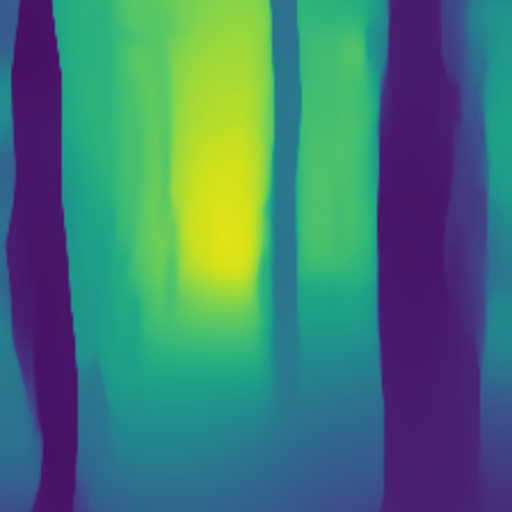} &
  \includegraphics[width=\tw]{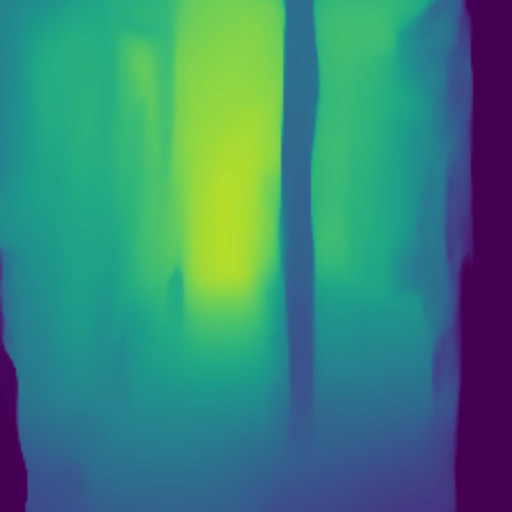} &
  \fcolorbox{black!20}{white}{\includegraphics[width=\pcw]{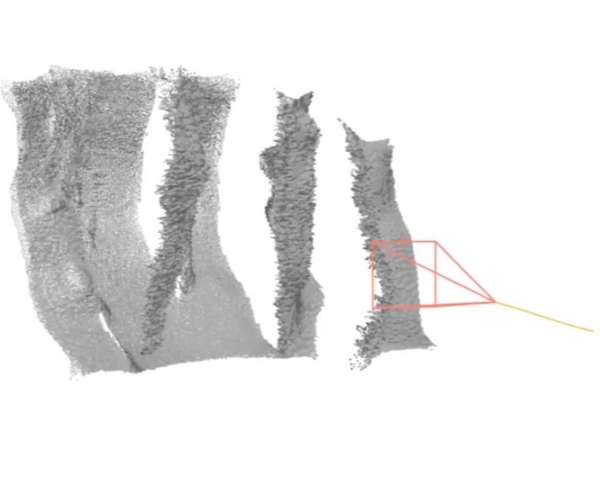}} \\[1pt]
  \multicolumn{7}{l}{\scriptsize \textbf{PAGE-4D.} \emph{``A serene forest path lined with bare trees, bathed in sunlight, inviting exploration and tranquility.''}} \\[4pt]
  \includegraphics[width=\tw]{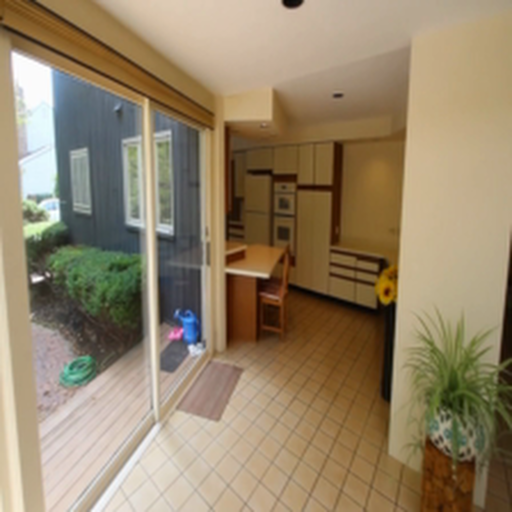} &
  \includegraphics[width=\tw]{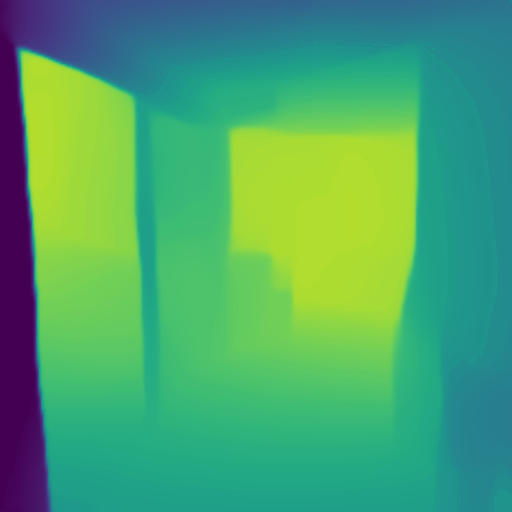} &
  \includegraphics[width=\tw]{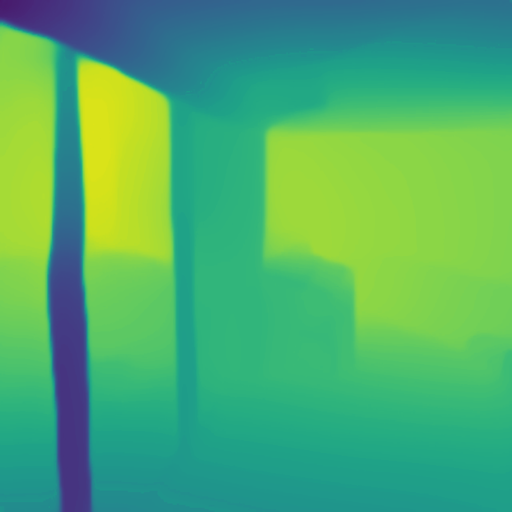} &
  \includegraphics[width=\tw]{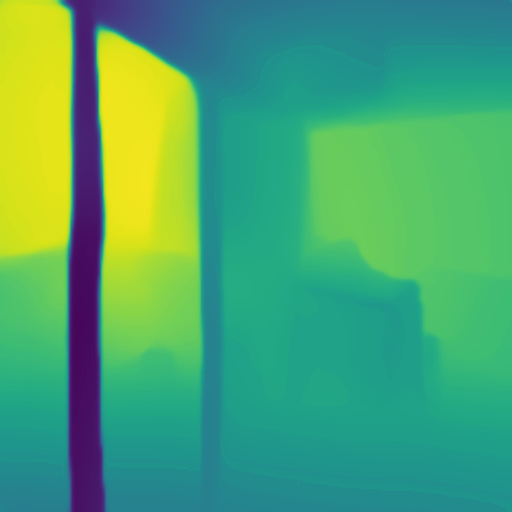} &
  \includegraphics[width=\tw]{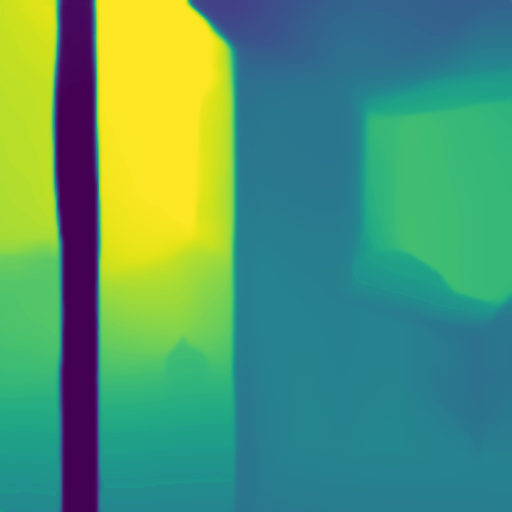} &
  \includegraphics[width=\tw]{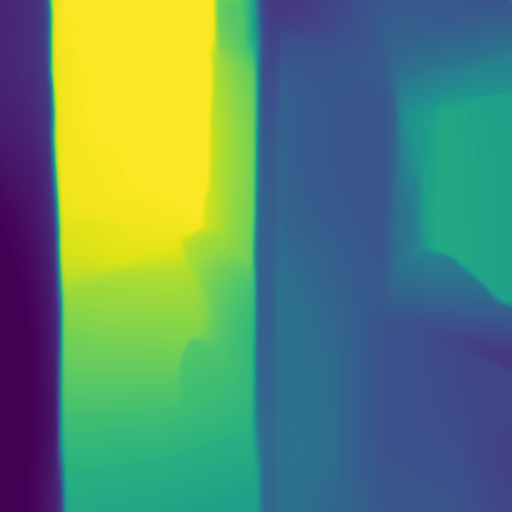} &
  \\[1pt]
  \multicolumn{7}{l}{\scriptsize \textbf{DAv2.} \emph{``A modern kitchen with tiled floors, a dining table, and large sliding glass doors leading to an outdoor patio area.''}} \\[4pt]
\end{tabular}
\vspace{-2mm}
\caption{\textbf{One generated sample, every output of the encoder's heads.} \modelname generates the features of a frozen encoder from a caption and a first frame, and the encoder's own heads decode them. In each row, the depth maps are decoded from the generated features of VGGT, PAGE-4D, or Depth Anything V2. For VGGT and PAGE-4D, the camera (red frustum, with its trajectory in yellow) and the point cloud are also decoded from the same features. Playable videos are on the project page.}
\label{fig:teaser}
\end{figure}

We propose \modelname, which makes the feature space of such an encoder the target of generation. Given a pretrained transformer whose features already support one or more frozen task heads, \modelname models the distribution of those features, and the generated representations pass through the same heads used for real inputs. A single generative model therefore produces, for example, depth, camera parameters, and dense geometry, without a separate generator for each output (Fig.~\ref{fig:teaser}). 
Making this work requires a latent space that both preserves pretrained features and supports effective generative modeling. Since the geometry of the features is not necessarily well described by the Euclidean latent spaces assumed by standard diffusion models, we compress encoder tokens into a hybrid product-of-spheres latent representation (where the direction is represented by a product-of-spheres, and each sphere has a radius sampled from a log-normal distribution). Respecting this geometry during generation, we apply rectified flow along spherical geodesics for the directional components and Euclidean flow in log-radius \citep{flow_matching,rectified_flow,riemannian_flow_matching}. To keep generated features compatible with the frozen heads, we use \emph{self-representation alignment} (self-REPA), a variant of REPA~\citep{repa} in which the target encoder itself provides the alignment signal.

For long sequences, we further extend the framework beyond the DiT's fixed training window. A temporal compressor expands the effective temporal context, while per-frame flow-time modulation, following the Diffusion Forcing formulation \citep{diffusion_forcing}, allows the same DiT to either generate a chunk of frames at once, or progressively generate long sequences one frame at a time (rolling generation). During rolling generation, previously generated context is held at or near the clean end of the flow while a new noisy position is denoised through attention to that context, avoiding explicit chunk-boundary autoregression.

We evaluate \modelname on four pretrained geometric encoders, VGGT~\citep{vggt}, PAGE-4D~\citep{page4d}, Depth Anything V2~\citep{dav2}, and DUSt3R~\citep{dust3r}, whose heads produce depth, camera parameters, and point maps. We further apply it to DINOv2 features decoded to RGB and to audio features (\S\ref{sec:beyond}). As baselines, we train DiTs that generate the raw features, as RAEs do for images~\citep{rae}, on PAGE-4D, Depth Anything V2, and DUSt3R. On these encoders, \modelname stays within 1-6\% of this baseline in depth-FVD, only significant under a bootstrap in 1 out of the 5 comparisons. Our model's depth-gradient KL is 1.7-5.3 times lower on each encoder, and its depth-gradient Wasserstein distance is significantly lower than that of both baselines on PAGE-4D and Depth Anything V2, indicating our method is able to much more capably model the distribution of these depth outputs.

Our main contributions are fourfold: (1) we propose \modelname, a framework for generative modeling directly in the task-aware representation space of a pretrained transformer, with generated features then processed by its frozen task heads; (2) we use a geometry-aware generative formulation combining a hybrid product-of-spheres latent representation, manifold-respecting rectified flow over directional and radial components, and self-representation alignment to the encoder being modeled; (3) we incorporate a long-form video extension through temporal compression and per-frame flow-time modulation, enabling rolling generation beyond the DiT's fixed training window; and (4) we show that \modelname stays close to diffusion in the raw features in depth-FVD with a 16-64 times smaller latent, twice the sampling speed, and 4-13 times less sampling (non-parameter) memory, and, in controlled ablations, that the hybrid latent improves depth-FVD over Gaussian and direction-only latents of comparable reconstruction quality.

\section{Related Work}
\label{sec:related}

\paragraph{Latent diffusion.} Latent diffusion \citep{stable_diffusion} trains a diffusion model \citep{ddpm} in the latent space of a pretrained autoencoder \citep{kingma2014vae}. Rectified flow and flow matching \citep{rectified_flow,stochastic_interpolants,flow_matching} learn the diffusion model in terms of the velocity of an interpolant between noise and data, and is used in large models such as Stable Diffusion 3 \citep{sd3}. Diffusion transformers \citep{dit} now also underlie latent video models \citep{video_ldm,svd,walt,latte,cogvideox}. The structure of the latent matters as well as its reconstruction quality, since latents that reconstruct equally well can differ substantially in how easily they are generated \citep{vavae,repa_e}. We use the rectified-flow objective with a modification for our geometry, but our VAE compresses the features of a pretrained encoder $E$ instead of pixels, so its latent retains the task-relevant structure that $E$ was trained to expose.
\vspace{-3mm}
\paragraph{Generation in semantic feature spaces.} RAEs \citep{rae} train a diffusion transformer (DiT) directly on the features of a frozen encoder such as DINOv2 and learn a decoder back to pixels. Meanwhile, REPA \citep{repa} aligns diffusion features with an external encoder. \modelname differs in three ways. The encoders we model come with task heads, so every sample can be decoded into each output the encoder supports without training an inverse model. It generates in a compact latent, 16 to 64 times smaller than the raw features, instead of in the features themselves. Its alignment target is the encoder being modeled and not an external one (\S\ref{sec:self-repa}).
\vspace{-3mm}
\paragraph{Flow matching on manifolds.} Diffusion models have been extended to Riemannian manifolds \citep{debortoli2022riemannian,huang2022riemannian}, and Riemannian flow matching \citep{riemannian_flow_matching} follows the same idea as the original flow matching except with the network predicting the geodesic velocity in the tangent space. Hyperspherical VAEs \citep{davidson2018hyperspherical,xu2018spherical} place latents on a sphere with a uniform prior, and Power Spherical posteriors \citep{power_spherical} avoid the numerical issues of the von Mises-Fisher distribution. Our latent space (\S\ref{sec:vae}) combines these ideas by pairing each spherical direction with a positive radius, which keeps the magnitude information that a purely spherical bottleneck discards, while still enforcing some geometric constraints. Each direction is generated with Riemannian flow on its sphere and each radius with Euclidean flow in log-radius, so the entire diffusion trajectory stays on the product manifold.
\vspace{-3mm}
\paragraph{Long sequence generation.} Autoregressive rollout and sequential chunk sampling accumulate errors at chunk boundaries. Diffusion Forcing \citep{diffusion_forcing} trains with an independent noise level per frame, so that one model can denoise a whole window in parallel or extend a sequence from clean past frames. DFoT~\citep{dfot} applies this to video diffusion transformers and conditions on a variable amount of clean history. Rolling Diffusion \citep{rolling_diffusion} and FIFO-Diffusion \citep{fifo_diffusion} assign higher noise levels to later frames of a sliding window, and CausVid \citep{causvid} distills a bidirectional video model into a causal one for streaming generation. We use the same per-frame noise levels in a feature space and add a temporal compressor, so that the fixed DiT window covers many more raw frames. Self Forcing~\citep{self_forcing} and Resampling Forcing~\citep{resampling_forcing} instead incorporate model-generated history during training, which is complementary to our framework and could be incorporated into the training of its DiT. Additionally, other methods for long-sequence diffusion have been introduced for non-video settings \cite{control_ar_diffusion}.
\vspace{-3mm}
\paragraph{Pretrained transformers with task heads.} DUSt3R \citep{dust3r} and its successors \citep{mast3r,monst3r,cut3r} regress point maps from image pairs or sequences, VGGT \citep{vggt} predicts depth, point maps, and camera pose from a set of frames, and DINOv2 \citep{dinov2} supports linear heads for segmentation and depth. \modelname assumes only a shared interface of token-based encoders and task heads, so the encoders and task heads are flexible and a parameter of our framework. We demonstrate it on four geometric encoders, a semantic image encoder, and an audio tokenizer. Marigold \citep{marigold} and DepthCrafter \citep{depthcrafter} instead repurpose image and video diffusion models as depth estimators for an observed input (rather than generating new depth entirely), while \modelname generates new scenes whose geometry the frozen heads decode.

\section{Methodology}
\label{sec:method}

\begin{figure}[t]
\begin{center}
\includegraphics[width=\linewidth]{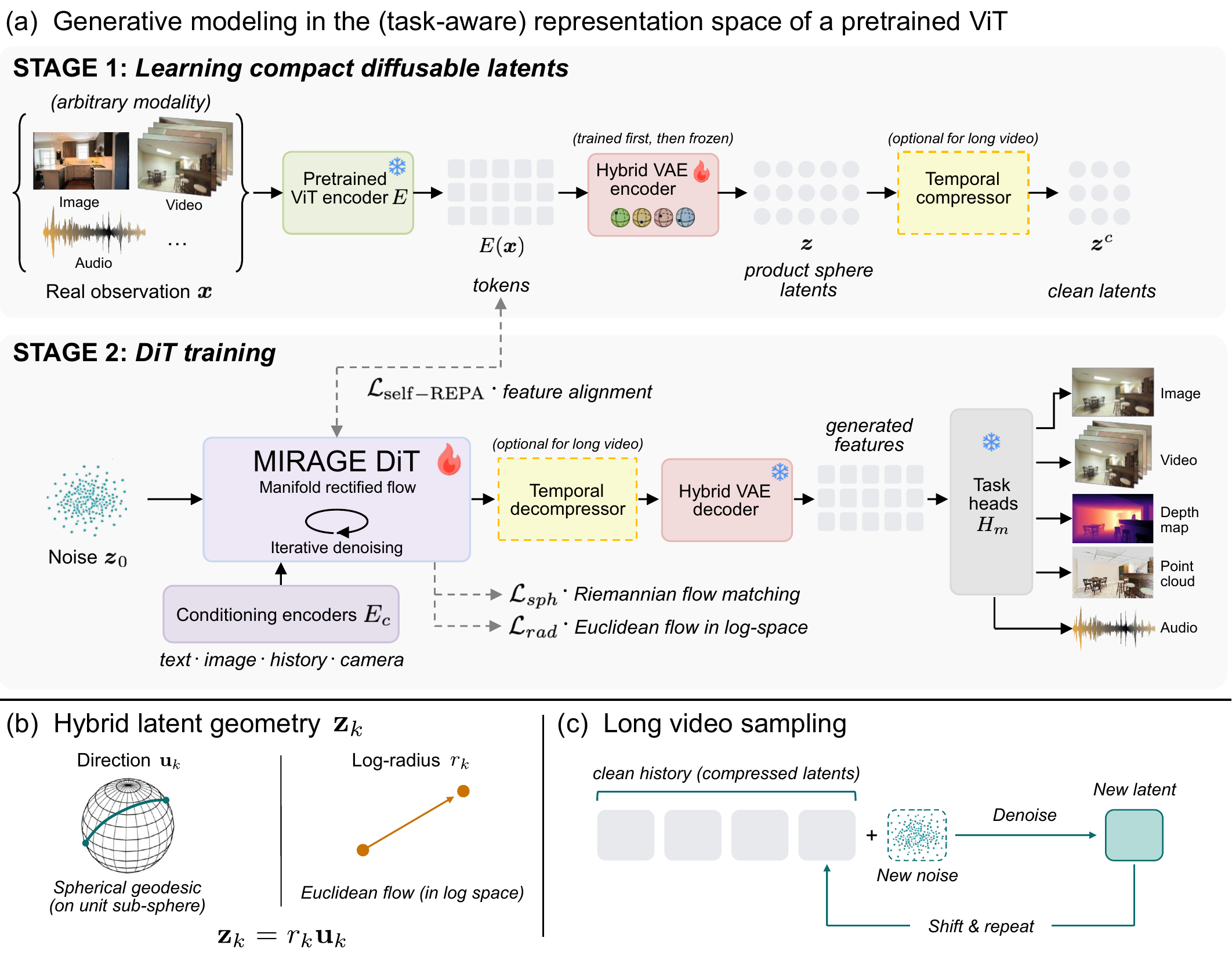}
\end{center}
\caption{Overview of \modelname. \textbf{(a) Stage 1:} a frozen pretrained transformer $E$ maps each input element to tokens $E(\bm{x}_n)$, and the frozen hybrid VAE encodes them into latents $\bm{z}$ on the product-of-spheres manifold $\mathcal{M}$. For long sequences, an optional frozen temporal compressor shortens the latent sequence. \textbf{Stage 2:} the DiT generates latents conditioned on the encoders $\{E_c\}$ and aligned to the features of $E$ by self-REPA. Generated latents pass through the optional decompressor and the VAE decoder back into the token space of $E$, where any frozen task head $H_m$ reads them to produce its output. \textbf{(b)} A spherical flow on the directions and a Euclidean flow in log-radius. \textbf{(c)} Long video sampling by denoising new latents conditioned on clean history and repeating the process.}
\label{fig:pipeline}
\end{figure}

\modelname turns a pretrained transformer with task heads into a generative model whose outputs live in the transformer's own feature space. We compress the transformer's features into a latent space tailored to their geometry, and train a diffusion model in that space. When the encoder $E$ has task heads $\{H_m\}$ (e.g. depth and point clouds), a single generated sample decodes into every modality the heads produce in one single generative pass. In addition, if the heads were trained jointly and are consistent, the outputs of \modelname inherit this consistency to the extent that the generated features match real ones, which \S\ref{sec:results} measures directly. The framework relies only on $E$ and $\{H_m\}$: $E$ maps inputs to token sequences, and each $H_m$ maps a token sequence to a task output. The same recipe applies whether the model generates a single element ($N = 1$), a short ordered sequence such as video frames or views of a scene that fits in one DiT forward pass ($1 < N \le N_{\max}$), or a longer sequence, which uses the extension of \S\ref{sec:longseq}. Fig.~\ref{fig:pipeline} gives an overview of \modelname.

\subsection{Framework and Notation}
\label{sec:framework}
Let $E: \mathcal{X} \to \mathbb{R}^{L \times D_E}$ be a frozen pretrained transformer that maps an input element $\bm{x} \in \mathcal{X}$ to $L$ tokens of dimension $D_E$. When features are taken from $F$ layers of $E$, they are concatenated per token, so that $D_E = F D_\ell$ with $D_\ell$ the width of one layer. Let $\{H_m\}_{m=1}^M$ be the frozen task heads of $E$, each of which decodes tokens into one output modality such as depth or RGB. The DiT also reserves one summary token per element. For VGGT and PAGE-4D it carries the latent of the encoder's camera token, a Euclidean vector generated jointly with the patch latents. For the other encoders it holds a single extra token.

Given $N \geq 1$ elements $\bm{x}_{1:N}$ (of the given input type), we (i) apply $E$ to each element (either jointly if the encoder takes multiple inputs, or else separately), (ii) encode each token sequence with the hybrid VAE into latents on a manifold $\mathcal{M}$ (\S\ref{sec:vae}), and (iii) train a velocity network $v_{\theta}$ to generate the joint latent sequence $\bm{z}_{1:N}$ with rectified flow on $\mathcal{M}$ (\S\ref{sec:flow}), conditioned on an ordered set of conditioning encoders $\{E_c\}$ (\S\ref{sec:conditioning}). At inference, the VAE decodes generated latents into the token space of $E$, and the heads $\{H_m\}$ turn them into outputs.

\subsection{Product-of-Spheres Latent Representation and Hybrid VAEs}
\label{sec:vae}
The raw tokens of $E$ usually have very large dimensionality, which makes diffusing them directly expensive (Table~\ref{tab:cost}) and require more parameters. \citet{s2vae} introduced S$^2$VAE, which compresses transformer features onto a product of unit spheres with Power Spherical posteriors \citep{power_spherical} and reconstructs them better than a Gaussian VAE. A product of unit spheres discards the norm of each sub-vector. However, we find that some magnitude information is useful for applying the conditioning, so we restore a controlled amount by introducing a radius per sphere. Each $D$-dimensional latent token therefore lives on the manifold
\begin{equation}
    \mathcal{M} = \prod_{k=1}^K (\mathbb{S}^{d-1} \times \mathbb{R}_{> 0}), \quad D = K \cdot d, \quad \bm{z} = \bigoplus_{k=1}^K  r_k \bm{u}_k, \quad \bm{u}_k \in \mathbb{S}^{d-1}, \; r_k \in \mathbb{R}_{>0}.
\end{equation}
where $\mathbb{S}^{d-1}$ is the unit sphere in $\mathbb{R}^d$, and a latent $\bm{z} \in \mathcal{M}$ decomposes into $K$ sub-latents, each a unit direction scaled by a radius. The radius reintroduces magnitude without returning to an unconstrained Gaussian latent, which \citet{s2vae} found performs worse than the product of spheres.

The VAE encoder outputs a Power Spherical distribution for each direction and a log-normal distribution for each radius. Both have closed-form KL divergences to their priors, the uniform distribution on the sphere and a standard normal on $\log r_k$. The radius KL is weighted at a small fraction of the direction KL, so that magnitude information survives the bottleneck (App.~\ref{app:hybrid-vae}). We call this model the hybrid VAE. It is trained on the features of $E$, with a feature reconstruction loss and the auxiliary terms listed in Table~\ref{tab:app-hyperparams}, and then frozen for all diffusion training.

\subsection{Rectified Flow on a Product-of-Spheres Manifold}
\label{sec:flow}
Standard rectified flow \citep{rectified_flow,flow_matching,stochastic_interpolants} draws noise $\bm{z}_0 \sim \mathcal{N}(\bm{0}, \bm{I})$ and data $\bm{z}_1 \sim p_{\text{data}}$, forms the interpolant $\bm{z}_t = (1 - t) \bm{z}_0 + t \bm{z}_1$, and trains a velocity network with the loss $\mathbb{E}_{t, \bm{z}_0, \bm{z}_1} [\|v_{\theta}(\bm{z}_t, t) - (\bm{z}_1 - \bm{z}_0)\|^2]$. This interpolant ignores the structure of $\mathcal{M}$. The straight line between two points on a sphere passes through its interior, so every intermediate latent leaves the manifold that the VAE is able to handle. We thus split the flow into a directional part and a radial part, each following the geometry of its component. In both parts the source distribution matches the VAE prior, uniform on each sphere and standard normal in log-radius.
\vspace{-3mm}
\paragraph{Directions: Riemannian flow matching.}
Each sub-latent has a direction $\bm{u}_k \in \mathbb{S}^{d-1}$. We interpolate between the noise and data directions along the great circle that connects them (SLERP),
\begin{equation}
    \bm{u}_k(t) = \frac{\sin((1 - t)\Omega_k)}{\sin \Omega_k}\, \bm{u}_{k,0} + \frac{\sin(t\Omega_k)}{\sin \Omega_k}\, \bm{u}_{k,1}, \quad \Omega_k = \arccos(\bm{u}_{k,0}^\top \bm{u}_{k,1}),
\end{equation}
which stays on $\mathbb{S}^{d-1}$ for all $t \in [0, 1]$. Numerically, pairs with $\bm{u}_{k,0}^\top \bm{u}_{k,1} > 0.9995$ fall back to normalized linear interpolation, and nearly antipodal pairs, with $\bm{u}_{k,0}^\top \bm{u}_{k,1} < -0.9995$, are perturbed slightly before interpolating. Its time derivative $\dot{\bm{u}}_k(t)$ lies in the tangent space at $\bm{u}_k(t)$. We project the network's predicted ambient vector for each sub-sphere onto this space using $\Pi_{\bm{u}}(\bm{w}) = \bm{w} - (\bm{w}^\top \bm{u})\bm{u}$ to obtain the directional velocity $\bm{v}_k^{\text{sph}}(\bm{z}_t, t, \bm{c})$. The directional loss is
\begin{equation}
    \mathcal{L}_{\text{sph}} = \mathbb{E}_{t, \bm{u}_0, \bm{u}_1}\left[\sum_{k=1}^K \|\bm{v}_k^{\text{sph}}(\bm{z}_t, t, \bm{c}) - \dot{\bm{u}}_k(t)\|_2^2\right].
\end{equation}
At sampling time, each Euler step moves along the sphere with the exponential map, so the trajectory always stays on $\mathbb{S}^{d-1}$.
\vspace{-3mm}
\paragraph{Radii: Euclidean flow in log-space.}
Each sub-latent also has a radius $r_k > 0$. A Gaussian source would place mass on negative radii, so we generate $\log r_k \in \mathbb{R}$ instead, where standard Euclidean rectified flow applies:
\begin{gather}
    \log r_k(t) = (1 - t) \log r_{k,0} + t \log r_{k,1}, \\
    \mathcal{L}_{\text{rad}} = \mathbb{E}_{t, r_0, r_1} \left[\sum_{k=1}^K \left(v_k^{\text{rad}}(\bm{z}_t, t, \bm{c}) - (\log r_{k,1} - \log r_{k,0})\right)^2\right].
\end{gather}
At sampling time, we integrate $\log r_k$ with Euler steps and exponentiate the result. At each step, the network receives the current direction and log-radius of each sub-latent separately (App.~\ref{app:dit-arch}).

The flow loss is $\mathcal{L}_{\text{flow}} = \mathcal{L}_{\text{sph}} + \mathcal{L}_{\text{rad}}$, plus a Euclidean rectified-flow term for the summary latent. A single forward pass predicts all velocities from shared conditioning and a shared flow-time input. Training times are drawn uniformly from $[0, 1]$.

\subsection{DiT Architecture}
\label{sec:dit}
The velocity network $v_{\theta}$ is a diffusion transformer \citep{dit} over the $N \cdot L$ latent tokens of a sequence. Each block factorizes attention into a spatial pass over the $L$ tokens of each element and a temporal pass over the $N$ elements at each token position. This reduces the cost of attention from $O(N^2 L^2)$ to $O(N L^2 + L N^2)$. Spatial attention uses rotary position embeddings over the 2D patch grid, and we use a learned per-element position embedding added to every token in order to encode temporal order. A block applies spatial attention, temporal attention, cross-attention to the conditioning tokens, and a SwiGLU MLP in turn, and each of these is modulated by adaptive layer normalization whose input is the sum of the pooled conditioning and a per-element flow-time embedding.

The flow time is a vector with one entry per element rather than a scalar. During training, we draw a shared time $t_{\text{s}}$ and independent per-element times $\tilde{t}_{1:N}$, and mix them with a curriculum coefficient $\alpha$ as $t_n = (1 - \alpha)\, t_{\text{s}} + \alpha\, \tilde{t}_n$. Training begins at $\alpha = 0$, which is standard rectified flow with one time per sample, and $\alpha$ ramps to $1$ over a warmup period. At $\alpha = 1$, each element has its own noise level as in Diffusion Forcing \citep{diffusion_forcing}. This enables the rolling sampler described in \S\ref{sec:longseq}.

\subsection{Modality-Agnostic Multi-Stream Conditioning}
\label{sec:conditioning}

Conditioning follows the multi-encoder design of Stable Diffusion 3 \citep{sd3} and comes from an ordered list of encoders $\{E_c\}_{c=1}^{C}$. Encoder $E_c$ maps its input $\vy_c$ to tokens $E_c(\vy_c) \in \mathbb{R}^{N_c \times D_c}$ and, optionally, to a pooled vector $\bar{E}_c(\vy_c) \in \mathbb{R}^{D_c}$. The DiT learns a token projection $W^{\mathrm{tok}}_c$ and a pooled projection $W^{\mathrm{pool}}_c$ for each stream. Cross-attention uses the concatenation of projected token sequences $\vc_{\mathrm{tok}} = [W^{\mathrm{tok}}_1 E_1(\vy_1), \ldots, W^{\mathrm{tok}}_C E_C(\vy_C)]$, and the summed pooled projections $\sum_c W^{\mathrm{pool}}_c \bar{E}_c(\vy_c)$ are added to the flow-time embedding that drives adaptive layer normalization. 

Our default configuration uses three streams: CLIP-L \citep{clip} and T5-large \citep{t5} text encoders, and DINOv2-base encoding of the first frame as an image reference. Nothing in the architecture depends on the number or type of streams. At the architectural level, adding, removing, or replacing a modality only requires its input encoder and the token and pooled projections of its stream.

\subsection{Self-REPA Alignment}
\label{sec:self-repa}
REPA \citep{repa} adds an auxiliary loss that aligns an intermediate representation of the DiT with the features of a pretrained encoder, which substantially speeds up convergence and improves sample quality. The alignment target is usually a strong external encoder such as DINOv2 \citep{dinov2}, chosen for the quality of its features on natural images.

Our setting offers a more direct target, the encoder $E$ whose features the DiT is learning to generate. Let $\bm{h}^{(b)}_{n,i}$ be the hidden state of token $i$ of element $n$ after DiT block $b$, computed from the noisy input $\bm{z}_t$, and let $g_{\phi}$ be a three-layer MLP projection head with a bottleneck. The self-REPA loss is the mean per-token cosine distance to layer $j$ of $E$ on the clean input,
\begin{equation}
    \mathcal{L}_{\text{self-REPA}} = \mathbb{E}_{\bm{x}, t} \left[ 1 - \frac{1}{NL} \sum_{n=1}^N \sum_{i=1}^L \cos \big(g_{\phi}(\bm{h}^{(b)}_{n,i}), \, E_{[j]}(\bm{x}_n)_i \big) \right],
\end{equation}
where $E_{[j]}(\bm{x}_n)_i$ is token $i$ of the output of layer $j$ of $E$ applied to $\bm{x}_n$. The reference configuration uses block $b = 5$ and the last layer of $E$. The full training objective is
    $\mathcal{L} = \mathcal{L}_{\text{flow}} + \lambda \, \mathcal{L}_{\text{self-REPA}}$,
with $\lambda = 0.5$ in all experiments. The projection head $g_{\phi}$ is used only in this loss and is discarded after training.
The alignment target and the generation target then describe the same features, so the auxiliary loss pulls the DiT toward the representation it must ultimately produce. No external encoder is needed either, since $E$ already computes these features at every step to produce the VAE inputs. \S\ref{sec:ablations} compares other alignment depths.

\subsection{Guidance, Normalization, and Parameter Averaging}
\label{sec:training-details}

For classifier-free guidance \citep{cfg}, all conditioning streams are jointly dropped with probability $0.35$ per sample, so guidance with scale $s$, $v^{\mathrm{cfg}}_\theta = v^{\mathrm{uncond}}_\theta + s(v^{\mathrm{cond}}_\theta - v^{\mathrm{uncond}}_\theta)$, strengthens the conditioning as a whole. Direction, log-radius, and summary latents are standardized separately to account for their different scales. Each uses per-channel means and variances estimated as exponential moving averages (decay $0.999$) over clean training latents. The same estimates normalize the DiT inputs and targets and de-normalize its outputs, and they are fixed at sampling.  We sample from an exponential moving average of the DiT weights with decay $0.999$.

\section{Extension to Long Sequences}
\label{sec:longseq}

A DiT trained on a window of $N_{\max}$ elements does not generalize directly to longer sequences, even though more noise tokens can be added at sampling time. We make two additions to address this.
\vspace{-3mm}
\paragraph{Temporal compressor.} A frozen temporal compressor $C: \mathcal{M}^R \to \mathcal{M}$ maps the latents of $R$ consecutive frames to one frame of compressed latents on the same product-of-spheres manifold. $C$ is a small transformer with one learned register token per spatial position. The register attends over the $R$ input frames at its position, and a direction head and a log-radius head map its output back onto $\mathcal{M}$. A paired decompressor $U: \mathcal{M} \to \mathcal{M}^R$ maps each compressed frame back to $R$ frames, and the two are trained before the DiT with a reconstruction loss on $U(C(\bm{z}_{1:R}))$ and a KL term on the compressed latents. The DiT then generates compressed latents, which $U$ expands before VAE decoding. With $R = 4$, a DiT window of $N_{\max}$ compressed frames spans $4 N_{\max}$ raw frames. In order to make this work with the self-REPA described above, we apply a transposed convolution on the compressed sequence to expand it to the same number of tokens as the base encoder, and then apply the auxiliary REPA head. 
\vspace{-3mm}
\paragraph{Per-frame flow times and rolling.} Because the DiT is trained with independent per-element flow times (\S\ref{sec:dit}), it can denoise some frames while treating others as clean context. The rolling sampler uses this in two phases. The initial phase denoises a full window of $N_{\max}$ frames from noise under a shared schedule. Each rolling step then shifts the window by one frame, places fresh noise in the last slot, and holds the other $N_{\max} - 1$ slots near the clean end of the flow. The DiT denoises only the new slot and sees the past frames through its own attention. The context level $t_c$ is a sampler setting, and we use $t_c = 1$, so the history is kept clean. Time patterns of the form $(t_c, \ldots, t_c, t)$ have nonzero probability under independent per-element sampling, so rolling ensures that the model sees inputs of the same kind it saw during training. With $R = 4$ and $N_{\max} = 8$, the first stage produces 32 raw frames and each rolling step adds 4 more.

\section{Experiments}
\label{sec:experiments}

Our experiments address five questions. Does generating in the compact \modelname latent match diffusion directly in the raw features of the encoder? What does each approach cost at sampling time? Do the outputs of the frozen heads remain consistent with one another on generated features? Can rolling generation extend beyond the training window of the DiT? Which choices of latent, flow, and architecture matter? Section~\ref{sec:results} answers the first four questions, and \S\ref{sec:ablations} the last.

\subsection{Experimental Setup}
\label{sec:setup}

\paragraph{Encoders and heads.} We use four pretrained geometric encoders, and for each one the heads it was released with serve as the frozen $\{H_m\}$. VGGT \citep{vggt} predicts per-frame depth, camera intrinsics and extrinsics, and dense point maps. PAGE-4D \citep{page4d} adds camera-refined 3D point maps. Depth Anything V2 \citep{dav2} is a monocular depth model with a DPT head \citep{dpt}. DUSt3R \citep{dust3r} takes pairs of frames and predicts point maps in a shared coordinate frame. The comparison with raw-feature diffusion uses PAGE-4D, Depth Anything V2, and DUSt3R. VGGT, our primary encoder, is used for the long-form experiments and the ablations, and together with PAGE-4D for the evaluation of decoded geometry. Two further encoders, DINOv2 decoded to RGB by the RAE decoder \citep{rae} and the Dasheng audio tokenizer \citep{dasheng}, are covered in \S\ref{sec:beyond} and App.~\ref{app:audio}.

\paragraph{Dataset.} We train on RealCam-Vid \citep{realcamvid}, which combines RealEstate10K \citep{realestate10k}, DL3DV-10K \citep{dl3dv}, and MiraData9K \citep{miradata}. We use its official train and test splits. RealEstate10K and DL3DV-10K contain mostly static scenes with calibrated cameras.

\paragraph{Training.} All DiTs use an effective batch of 64 clips per optimizer step, bf16 mixed precision, gradient checkpointing, and AdamW with learning rate $10^{-4}$, 3000 warmup steps, and cosine decay to $10^{-6}$. The base DiT has 12 layers, hidden size 1152, and 16 heads, for about 489M trainable parameters. All models are evaluated with EMA weights. The long-sequence models are fine-tuned from a long-sequence base model trained with the temporal compressor. The temporal compressor uses $R = 4$ and hidden size 256, and is trained for 20k steps and then frozen. Table~\ref{tab:app-hyperparams} lists all hyperparameters.

\paragraph{Baselines.} We compare against the RAE stage-2 DiT \citep{rae}, which diffuses directly in the frozen encoder's features without a VAE bottleneck. We train it on the features of each encoder, with the same conditioning streams as \modelname (CLIP-L, T5-large, and the DINOv2 image reference), at two sizes. RAE-XL is its released XL configuration, with 1.04B to 1.07B parameters depending on the feature width. RAE-matched halves the depth of the DiT, giving 623M to 661M parameters, the closest size to the 489M \modelname model. The \modelname model for Depth Anything V2 is trained on the long RealCam-Vid captions like its baselines but sampled with the short captions.

\paragraph{Evaluation.} Each sample is conditioned on the caption and first frame of a RealCam-Vid test clip. Its reference is the real clip passed through the same frozen encoder and heads that decode the samples, so \modelname and the baselines share one target per encoder. We report three kinds of depth metrics. \emph{Depth-FVD} \citep{fvd} applies an I3D network \citep{i3d} to colorized depth videos. It is a distributional measure of depth-video quality rather than of geometric accuracy, and its per-clip normalization makes it insensitive to global scale. \emph{Hist} KL and Wasserstein divergences compare the distributions of log-depth values over all pixels and are sensitive to scale. \emph{Grad} divergences compare the distributions of absolute depth gradients and measure local depth structure. Uncertainty comes from a paired bootstrap over test clips. App.~\ref{app:eval-protocol} gives the test subsets, preprocessing, and binning.

\subsection{Results}
\label{sec:results}
\begin{table}[!t]
    \centering
    \footnotesize
    \caption{\textbf{Depth generation on the first 128 RealCam-Vid test clips at a fixed 8-frame window.} DUSt3R uses the first frame pair of each clip. Hist and Grad denote KL and Wasserstein divergences of log-depth and depth-gradient histograms (\S\ref{sec:setup}). RAE-XL is not reported for DUSt3R. All heads run in fp32. Lower is better, and the best value per encoder is in bold. $^{\dagger}$The difference from RAE-matched is significant in either direction: the 95\% paired bootstrap interval of the ratio excludes 1 (Table~\ref{tab:app-bootstrap}). Column headers give the scale of each metric, so $(\times 10^{2})$ means the table shows 100 times the divergence.}
    \label{tab:main}
    \setlength{\tabcolsep}{4pt}
    \begin{tabular}{l l r r r r r r}
    \toprule
    Encoder & Model & Params & Depth-FVD & Hist KL & Hist W & Grad KL & Grad W \\
     & & & & $(\times 10^{2})$ & $(\times 10^{2})$ & $(\times 10^{3})$ & $(\times 10^{3})$ \\
    \midrule
    \multirow{3}{*}{PAGE-4D} & RAE-XL      & 1.07B & \textbf{7.35} & 4.19 & 7.01 & 5.16 & 0.80 \\
                             & RAE-matched & 661M  & 7.47 & \textbf{3.75} & 6.31 & 5.46 & 0.78 \\
                             & \modelname  & 489M  & 7.67 & 4.15 & \textbf{5.30} & \textbf{1.32}$^{\dagger}$ & \textbf{0.26}$^{\dagger}$ \\
    \midrule
    \multirow{3}{*}{DAv2}    & RAE-XL      & 1.04B & 6.52 & 0.77 & \textbf{2.85} & 1.48 & 2.04 \\
                             & RAE-matched & 634M  & \textbf{6.28} & \textbf{0.75} & 2.89 & 0.95 & 1.46 \\
                             & \modelname  & 489M  & 6.67$^{\dagger}$ & 1.11 & 6.21$^{\dagger}$ & \textbf{0.57} & \textbf{0.83}$^{\dagger}$ \\
    \midrule
    \multirow{2}{*}{DUSt3R}  & RAE-matched & 623M  & \textbf{3.58} & 1.26 & 2.95 & 0.52 & 0.17 \\
                             & \modelname  & 489M  & 3.63 & \textbf{0.79} & \textbf{1.39} & \textbf{0.10} & \textbf{0.05} \\
    \bottomrule
    \end{tabular}
\end{table}

\paragraph{\modelname matches raw-feature diffusion with a much smaller latent.} Table~\ref{tab:main} compares \modelname with RAE-matched and RAE-XL at a fixed 8-frame window. On all three encoders, the depth-FVD of \modelname is within 1-6\% of the baselines, and only the 6\% gap to RAE-matched on Depth Anything V2 is significant. \modelname has the lowest depth-gradient divergences on every encoder, so it better preserves local depth structure. On Depth Anything V2 it also has a larger depth-value Wasserstein distance than RAE-matched, the only significant difference in the depth-value histograms, which traces back to a 5\% depth reduction introduced by its VAE (App.~\ref{app:vae-ceiling}). Growing the RAE baseline to XL size changes little at this training budget. %

\begin{table}[!t]
    \centering
    \footnotesize
    \caption{\textbf{Sampling cost per 8-frame sample on a single NVIDIA H100 GPU.} Measurements use batch size 1, 50 Euler steps, and classifier-free guidance, with the first batch excluded. Memory denotes peak allocation beyond the loaded models. Speed-ups and memory ratios are relative to \modelname for the same encoder. VGGT has the same sampling speed as PAGE-4D.}
    \label{tab:cost}
    \setlength{\tabcolsep}{4pt}
    \begin{tabular}{l l r r r r}
    \toprule
    Encoder & Model & Params & Channels per token & Seconds per sample & Peak memory (GB) \\
    \midrule
    \multirow{3}{*}{PAGE-4D} & RAE-XL      & 1.07B & 8192 & 20.00 ($3.4\times$) & 16.59 ($13.0\times$) \\
                             & RAE-matched & 661M  & 8192 & 12.16 ($2.1\times$) & 15.88 ($12.4\times$) \\
                             & \modelname  & 489M  & 128  & 5.89                & 1.28 \\
    \midrule
    \multirow{3}{*}{DAv2}    & RAE-XL      & 1.04B & 3072 & 19.76 ($3.3\times$) & 7.66 ($4.8\times$) \\
                             & RAE-matched & 634M  & 3072 & 11.90 ($2.0\times$) & 6.93 ($4.3\times$) \\
                             & \modelname  & 489M  & 128  & 5.93                & 1.60 \\
    \bottomrule
    \end{tabular}
\end{table}

\paragraph{Sampling is 2-3 times faster with 4-13 times less memory.} Per 8-frame sample, \modelname is 2.0-2.1 times faster than RAE-matched and 3.3-3.4 times faster than RAE-XL, and it needs 4-13 times less GPU memory beyond the model weights (Table~\ref{tab:cost}). The difference comes from the width of each token. \modelname processes 128 latent channels per token, against the 3072 or 8192 channels of the raw features, which also makes the RAE network larger. Decoding through the VAE and the frozen heads adds 0.04-0.05 seconds per sample.

\begin{figure}[t]
\begin{center}
\includegraphics[width=\linewidth]{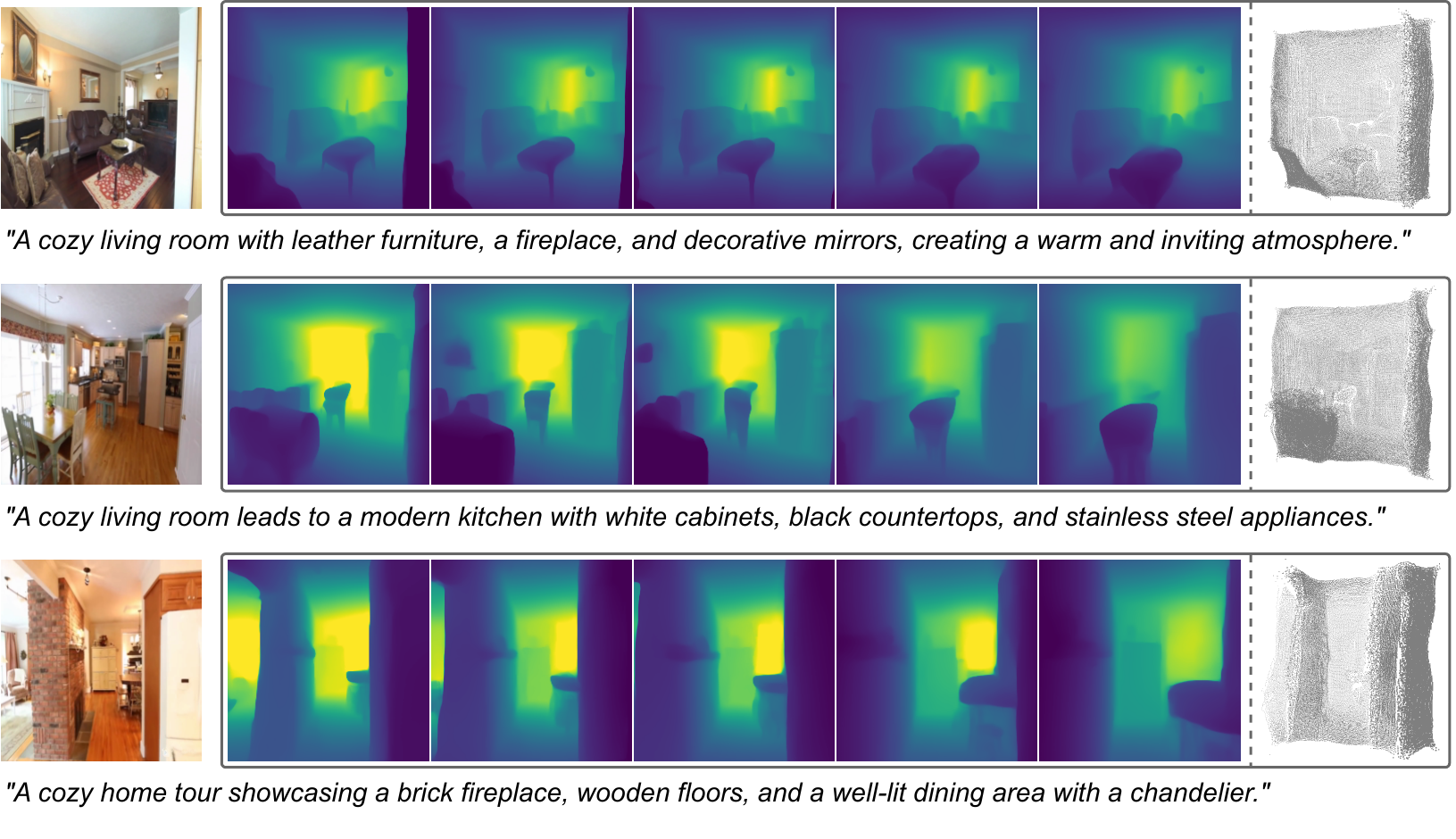}
\end{center}
\caption{\textbf{Qualitative samples with VGGT}. Each row shows the conditioning input frame, representative depth maps decoded from the \modelname-generated VGGT feature sequence, and the corresponding 3D point cloud produced by the frozen VGGT task head. The text prompt used for conditioning is shown below each example.}
\label{fig:temp5}
\end{figure}

\paragraph{The frozen heads remain largely consistent on generated features.} Because all outputs of a sample are decoded from the same generated features, they can be checked against each other. The cross-head error between depth unprojected with the predicted camera and the predicted point map is 0.280 on generated VGGT features against 0.276 on real ones, and 0.230 against 0.215 on PAGE-4D (Table~\ref{tab:geo}). Reprojection errors across frames remain higher than on real clips, particularly at a 4-frame offset, which leaves room for improving multi-view consistency. For DUSt3R, \modelname matches the distribution of point density more closely than RAE-matched (App.~\ref{app:pointcloud}). Fig.~\ref{fig:temp5} shows depth maps and point clouds decoded from generated VGGT features.

\paragraph{Long-form setting.} Among the compared models, only \modelname is trained for rolling generation. The RAE stage-2 DiT is trained on a fixed 8-frame window and cannot condition on past frames, and concatenating its independently sampled 8-frame chunks produces a discontinuity at every chunk boundary (App.~\ref{app:rolling}). We therefore evaluate \modelname on its own, on 64-frame VGGT videos generated as a window of 8 compressed frames followed by 8 rolling steps. A camera-conditioned variant also receives the camera trajectory annotated in RealCam-Vid for the test clip as an additional conditioning stream, as in camera-controlled video models \citep{motionctrl,cameractrl}. It evaluates generation under a specified trajectory rather than from the caption and first frame alone.

\begin{table}[!t]
    \centering
    \footnotesize
    \caption{\textbf{Long-form generation with the rolling sampler on VGGT.} Each video contains 64 raw frames; results are reported on the first 500 test clips. Metrics and units match Table~\ref{tab:main}. All task heads are evaluated in FP32. Lower is better for all metrics.}
    \label{tab:longform}
    \setlength{\tabcolsep}{4pt}
    \begin{tabular}{l r r r r r}
    \toprule
    Conditioning & Depth-FVD & Hist KL & Hist W & Grad KL & Grad W \\
     & & $(\times 10^{2})$ & $(\times 10^{2})$ & $(\times 10^{3})$ & $(\times 10^{3})$ \\
    \midrule
    Text and first frame                   & 15.10 & 102.6 & 64.3 & 253.1 & 3.98 \\
    Text, first frame and camera trajectory & 12.21 & 76.8 & 62.0 & 20.6 & 2.27 \\
    \bottomrule
    \end{tabular}
\end{table}

\paragraph{Camera conditioning improves long-form generation.} Camera conditioning lowers depth-FVD from 15.10 to 12.21 and the gradient KL by a factor of 12 (Table~\ref{tab:longform}). The large histogram divergences of both variants come mostly from depth scale. Generated depth is about twice the reference depth over the rollout, and median normalization brings the histogram KL of the camera-conditioned model down to about 1 in the units of Table~\ref{tab:longform}.

\paragraph{Conditioning on past frames helps on its own.} On the fixed-window VGGT model without camera conditioning, rolling generation lowers 64-frame depth-FVD from 12.10 to 9.74 compared with independently sampled 8-frame windows. It also removes the excess depth change at window boundaries, which is about 10 times the within-window change for independent windows. Both results hold at 128 frames (Table~\ref{tab:rolling}).

\paragraph{Beyond geometric encoders.}\label{sec:beyond} The same recipe applies to encoders outside geometry. On DINOv2-B features decoded to RGB by the RAE decoder of that encoder~\citep{rae}, \modelname reaches FID~\citep{fid} 35.8, FVD 10.8, and CLIP score 0.295 on 500 test clips. On Dasheng audio features~\citep{dasheng}, it reaches a CLAP score of 0.455 on 883 held-out AudioCaps clips~\citep{audiocaps}, against 0.527 for our VAE round trip and 0.583 for real audio (App.~\ref{app:audio}).

\subsection{Ablations}
\label{sec:ablations}
\begin{table}[!t]
    \centering
    \footnotesize
    \caption{\textbf{Latent and flow geometry on VGGT, first 500 test clips, fixed 8-frame window, after 70k training steps.} Units match Table~\ref{tab:main}. The depth-FVD ratio to ours has a 95\% paired bootstrap interval. The real near-static rate is 10.0\% by construction (App.~\ref{app:geo-metrics}). Best value per column in bold.}
    \label{tab:geom-ablation}
    \setlength{\tabcolsep}{3pt}
    \resizebox{\linewidth}{!}{%
    \begin{tabular}{l r c r r r r r}
    \toprule
    VAE, flow & Depth-FVD & Ratio to ours & Hist KL & Hist W & Grad KL & Grad W & Near-static \\
     & & [95\% CI] & $(\times 10^{2})$ & $(\times 10^{2})$ & $(\times 10^{3})$ & $(\times 10^{3})$ & clips \\
    \midrule
    Hybrid, manifold (ours)    & 4.13          & 1                 & 8.29          & 16.02         & \textbf{10.39} & 0.70          & 2.2\% \\
    Hybrid, straight-line      & \textbf{3.78} & 0.92 [0.88, 0.95] & 6.55          & 11.42         & 10.87          & 0.96          & 20.2\% \\
    Gaussian, flat Euclidean   & 4.49          & 1.09 [1.05, 1.13] & \textbf{4.26} & \textbf{9.26} & 12.67          & \textbf{0.67} & 0.0\% \\
    Gaussian, polar manifold   & 5.05          & 1.22 [1.17, 1.27] & 15.41         & 19.23         & 17.32          & 0.85          & 1.2\% \\
    Direction-only, manifold   & 5.52          & 1.34 [1.28, 1.40] & 18.80         & 20.20         & 55.30          & 2.02          & 0.0\% \\
    \bottomrule
    \end{tabular}}
\end{table}
\begin{table}[!t]
    \centering
    \footnotesize
    \caption{Ablations on VGGT, first 500 test clips, with every model evaluated after 70k training steps. Each row changes one setting of the reference configuration and is retrained from scratch. Every row decodes depth with bf16 heads, so the table reports only depth-FVD and the depth-value histograms, which head precision changes little in absolute terms (App.~\ref{app:vae-ceiling}). The long-sequence reference is not evaluated on 500 clips, so that group compares the variants with one another. Lower is better throughout, and the best value per group is in bold.}
    \label{tab:ablations}
    \begin{tabular}{l r r r}
    \toprule
    Setting & Depth-FVD & Hist KL $(\times 10^{2})$ & Hist W $(\times 10^{2})$ \\
    \midrule
    \multicolumn{4}{l}{\emph{Fixed window, 32 frames}} \\
    $\quad$Reference                                        & 4.80 & 1.62 & \textbf{4.49} \\
    $\quad$No per-token cross-attention (pooled adaLN only) & 6.54 & 2.05 & 6.26 \\
    $\quad$No DINOv2 image reference (text only)            & 5.37 & 5.35 & 11.57 \\
    $\quad$No T5 (CLIP-L only)                              & 4.89 & 5.03 & 11.14 \\
    $\quad$No self-REPA                                     & 5.17 & 1.21 & 5.72 \\
    $\quad$Self-REPA at block 9 instead of 5                & \textbf{4.78} & 1.31 & 5.49 \\
    $\quad$Self-REPA at blocks 5 and 9                      & 4.92 & 2.00 & 8.56 \\
    $\quad$Shared flow time (no per-frame times)            & 4.86 & \textbf{0.93} & 5.51 \\
    \midrule
    \multicolumn{4}{l}{\emph{Long sequence, 64 frames}} \\
    $\quad$No temporal compressor                           & 9.18 & 5.57 & 14.82 \\
    $\quad$Constant context probability ($p_{\text{ctx}} = 0.5$) & 4.76 & 1.93 & 8.98 \\
    $\quad$Anti-static loss (weight 0.05)                   & 4.87 & \textbf{1.85} & 8.84 \\
    $\quad$Attention expander for self-REPA                 & \textbf{4.47} & 2.10 & \textbf{7.39} \\
    \bottomrule
    \end{tabular}
\end{table}

We run two groups of ablations on VGGT, with every DiT trained for 70k steps. The first varies the latent and the flow and is evaluated with fp32 heads on 8-frame windows (Table~\ref{tab:geom-ablation}). The second changes one component of the reference configuration at a time on 32-frame and 64-frame clips with bf16 heads (Table~\ref{tab:ablations}), so its values are not comparable with those of the first.

\paragraph{The hybrid latent outperforms Gaussian and direction-only latents.} The three VAEs of Table~\ref{tab:geom-ablation} differ only in the bottleneck and reconstruct features to within 0.3\% cosine similarity, and the five DiTs share architecture, conditioning, data, and budget. Both hybrid variants reach lower depth-FVD than every other latent, including the matched Gaussian baseline, although that baseline has better depth-value histograms. Under the same manifold flow, replacing the hybrid latent with a Gaussian one raises depth-FVD by 22\% and gradient KL by a factor of 1.7, and removing the radii raises them by 34\% and a factor of 5.3.

\paragraph{The manifold flow avoids near-static collapse.} Straight-line flow on the hybrid latent reaches the lowest depth-FVD, but 20.2\% of its clips are near-static, twice the real rate of 10.0\%. The manifold flow lowers this to 2.2\% and improves both gradient metrics. Straight-line flow also gives lower multi-view consistency errors, in part because it generates less motion (App.~\ref{app:flow-consistency}). We retain the manifold flow.

\paragraph{Conditioning, self-REPA, and flow times.} Per-token cross-attention matters most among the conditioning choices. Keeping only pooled adaLN conditioning raises depth-FVD from 4.80 to 6.54 (Table~\ref{tab:ablations}). Dropping the DINOv2 or T5 stream changes depth-FVD less but more than triples the depth-histogram KL, so the per-token streams shape the distribution of scene depth. Removing self-REPA raises depth-FVD to 5.17, while moving its head from block 5 to block 9 changes little. A shared flow time matches the reference in depth-FVD, so the per-frame times that rolling generation requires cost little short-clip quality.

\paragraph{Temporal compression matters most for long sequences.} Removing the temporal compressor roughly doubles depth-FVD (9.18, against 4.47 to 4.87 for all other long-sequence variants) and nearly triples the histogram KL. A constant context probability or an anti-static loss changes depth-FVD little, and an attention expander for self-REPA gives the lowest depth-FVD.

\section{Conclusion}

We have shown that a pretrained transformer with task heads can be turned into a generative model of its own feature space, in which a single generated sample decodes into every output the heads support. \modelname achieves this with a hybrid product-of-spheres VAE, a rectified flow that follows the geometry of this latent, self-REPA alignment to the encoder being modeled, and a temporal compressor with per-frame flow times for rolling generation. The same recipe applies to four geometric encoders, to DINOv2 features decoded to RGB, and to audio.

Against diffusion in the raw features of PAGE-4D, Depth Anything V2, and DUSt3R, \modelname stays within 1-6\% in depth-FVD and better preserves local depth structure, while working in a latent 16-64 times smaller and sampling 2.0-3.4 times faster with 4-13 times less memory. Controlled ablations show that the latent itself matters, since the hybrid latent improves depth-FVD over Gaussian and direction-only latents of comparable reconstruction quality.

Because the frozen heads are used for every sample, \modelname inherits their limits along with their capabilities. Sample quality is bounded by the heads and by how faithfully the VAE reconstructs the features, and improvements to either carry over directly. The main weaknesses we observe are a depth-scale error in long rollouts, higher multi-view reprojection error than on real clips, and a depth reduction of about 5\% introduced by the Depth Anything V2 VAE. Any pretrained encoder that produces tokens and comes with task heads fits the same interface, and so our method is capable of producing a generator for any such model.

\section*{AI Use Statement}
In this work, we used generative AI tools to help revise the text of this paper and to help write and debug the scripts for evaluation and cluster jobs. The research questions, method, experiments, and conclusions are our own. We checked all text and code produced with this assistance and take full responsibility for the content of the paper.

\section*{Reproducibility Statement}
\S\ref{sec:method} and \S\ref{sec:longseq} define every component of \modelname, and App.~\ref{app:hybrid-vae} and~\ref{app:dit-arch} give the hybrid VAE objective and the full DiT architecture. Table~\ref{tab:app-hyperparams} lists the hyperparameters of every training stage. All four encoders and their task heads are publicly released checkpoints, and RealCam-Vid and its subsets are public datasets. \S\ref{sec:setup} specifies the training data and the RAE baselines, and App.~\ref{app:eval-protocol} specifies the test clips used for evaluation, the fixed per-clip sampling seeds, and each metric with its binning, colormap, and feature network. All task heads run in fp32 at evaluation, except in the component ablations of Table~\ref{tab:ablations}, which share bf16 heads across rows, and App.~\ref{app:vae-ceiling} shows how strongly head precision affects the gradient metrics. App.~\ref{app:bootstrap} describes the bootstrap behind the reported intervals. Playable videos of generated samples are available on the project page.

\section*{Acknowledgments}
This research was supported in part by KUIS AI Center Research Awards to Andrew Bond and Hakan Çapuk and by the Scientific and Technological Research Council of Turkey (TÜBİTAK) under the 2247-A Program (Grant No. 123C550) awarded to Aykut Erdem. E. Erdem is funded by the project TUBITAK 2247-A National Outstanding Researchers Program Award No. 123C542. We acknowledge the EuroHPC Joint Undertaking for granting access to the EuroHPC supercomputer MareNostrum 5, hosted by the Barcelona Supercomputing Center (BSC) in Spain, through a national access call coordinated by TÜBİTAK.

\bibliography{iclr2027_conference}
\bibliographystyle{iclr2027_conference}

\appendix
\newpage
\renewcommand{\thefigure}{A\arabic{figure}}
\renewcommand{\thetable}{A\arabic{table}}
\setcounter{figure}{0}
\setcounter{table}{0}

\section*{Appendix}
\label{sec:appendix}
The appendix contains the hybrid VAE details (\S\ref{app:hybrid-vae}), 
the full DiT architecture (\S\ref{app:dit-arch}), implementation details 
and hyperparameters (\S\ref{app:hyperparams}), the evaluation protocol 
(\S\ref{app:eval-protocol}), the VAE ceiling and head-precision analysis 
(\S\ref{app:vae-ceiling}), bootstrap intervals (\S\ref{app:bootstrap}), 
geometric evaluation metrics (\S\ref{app:geo-metrics}), point-cloud 
evaluation (\S\ref{app:pointcloud}), the comparison of rolling with 
independent sampling (\S\ref{app:rolling}), the geometric consistency 
of the two flows on the hybrid latent (\S\ref{app:flow-consistency}), 
audio experiments (\S\ref{app:audio}), additional qualitative 
results (\S\ref{app:qualitative}), failure cases (\S\ref{app:failure-cases}), and limitations and future work (\S\ref{app:limitations}).

\FloatBarrier
\section{Hybrid VAE: Log-radius Extension}
\label{app:hybrid-vae}

\citet{s2vae} derive the direction side of the hybrid VAE in full, including the Power Spherical posterior on $\mathbb{S}^{d-1}$, the uniform prior, and their closed-form KL. Here we describe the log-radius extension.

\paragraph{Variational family.} Let $\vx \in \mathcal{X}$ be an input element and $E(\vx) \in \mathbb{R}^{L \times D_E}$ its encoder output. For each token $i \in \{1, \ldots, L\}$ and sub-sphere $k \in \{1, \ldots, K\}$, the VAE encoder outputs parameters $(\mu^r_{i,k}, \sigma^r_{i,k}) \in \mathbb{R} \times \mathbb{R}_{>0}$ of the log-normal posterior
$$
q_\phi(\log r_{i,k} \mid \vx) \;=\; \mathcal{N}\!\big(\mu^r_{i,k}(\vx),\; (\sigma^r_{i,k}(\vx))^2\big) .
$$
The prior is a standard normal on the log-radius, $p(\log r_{i,k}) = \mathcal{N}(0, 1)$, centered at unit radius.

\paragraph{Closed-form KL.} The KL divergence between the posterior and the prior for token $i$ and sub-sphere $k$ is
$$
\mathrm{KL}\!\big(q_\phi \,\|\, p\big)_{i,k} \;=\; \tfrac{1}{2}\!\left[\, (\mu^r_{i,k})^2 + (\sigma^r_{i,k})^2 - 1 - \log(\sigma^r_{i,k})^2 \,\right] ,
$$
summed over sub-spheres and averaged over tokens. We write $\mathrm{KL}^{\vu}$ for the direction-side KL of~\citet{s2vae}, between the Power Spherical posterior and the uniform distribution on $\mathbb{S}^{d-1}$.

\paragraph{Combined objective.} The KL part of the VAE loss is
$$
\mathcal{L}_{\mathrm{KL}} \;=\; \beta\, w(s) \left( \mathrm{KL}^{\vu} \;+\; \rho\, \mathrm{KL}^{\log r} \right) ,
$$
with $\beta = 10^{-4}$, a radius weight $\rho = 0.05$, and a weight $w(s)$ that ramps linearly from $0$ to $1$ over the first $5000$ training steps. The log-radius posterior is initialized with standard deviation $0.5$. The small radius weight lets magnitude information pass through the bottleneck while the directions are regularized toward their full prior. The remaining terms are the feature reconstruction loss (MSE plus a cosine term on the decoded features) and the auxiliary losses of \citet{s2vae}, with the weights listed in Table~\ref{tab:app-hyperparams}.

\FloatBarrier
\section{Factorized Diffusion Transformer: Full Architecture}
\label{app:dit-arch}

Each DiT block applies four residual sub-layers in order: (1) self-attention within each element, (2) self-attention across elements, (3) cross-attention to the concatenated conditioning tokens $\vc_{\mathrm{tok}}$ of the three streams (CLIP-L, T5-large, DINOv2 image reference), and (4) a SwiGLU feed-forward network. Each sub-layer is preceded by adaptive layer normalization, and its output is scaled by a learned residual gate.

\paragraph{Position embeddings.} Self-attention within an element uses rotary position embeddings~\citep{su2021roformer} over the 2D grid of patch tokens, and the summary token receives no rotary embedding. It is identified by a learned token embedding instead. A learned absolute embedding $\vp_n \in \mathbb{R}^{D_{\mathrm{DiT}}}$ is added to every token of element $n$ at the input of the DiT, and it is the only source of sequence order.

\paragraph{Modulation.} The shift, scale, and gate of each sub-layer are predicted by a per-block MLP from the sum of the flow-time embedding and the pooled conditioning $\sum_c W^{\mathrm{pool}}_c \bar{E}_c(\vy_c)$. The model stacks 12 blocks with hidden size $1152$ and $16$ heads of dimension $72$.

\paragraph{Cross-attention scale.} Each block has a learnable scalar $\gamma_l \in \mathbb{R}$ that multiplies the cross-attention residual, initialized to $\gamma_l = 2.0$, so the network can adjust the strength of conditioning with depth.

\begin{figure}[t]
\begin{center}
\includegraphics[width=\linewidth]{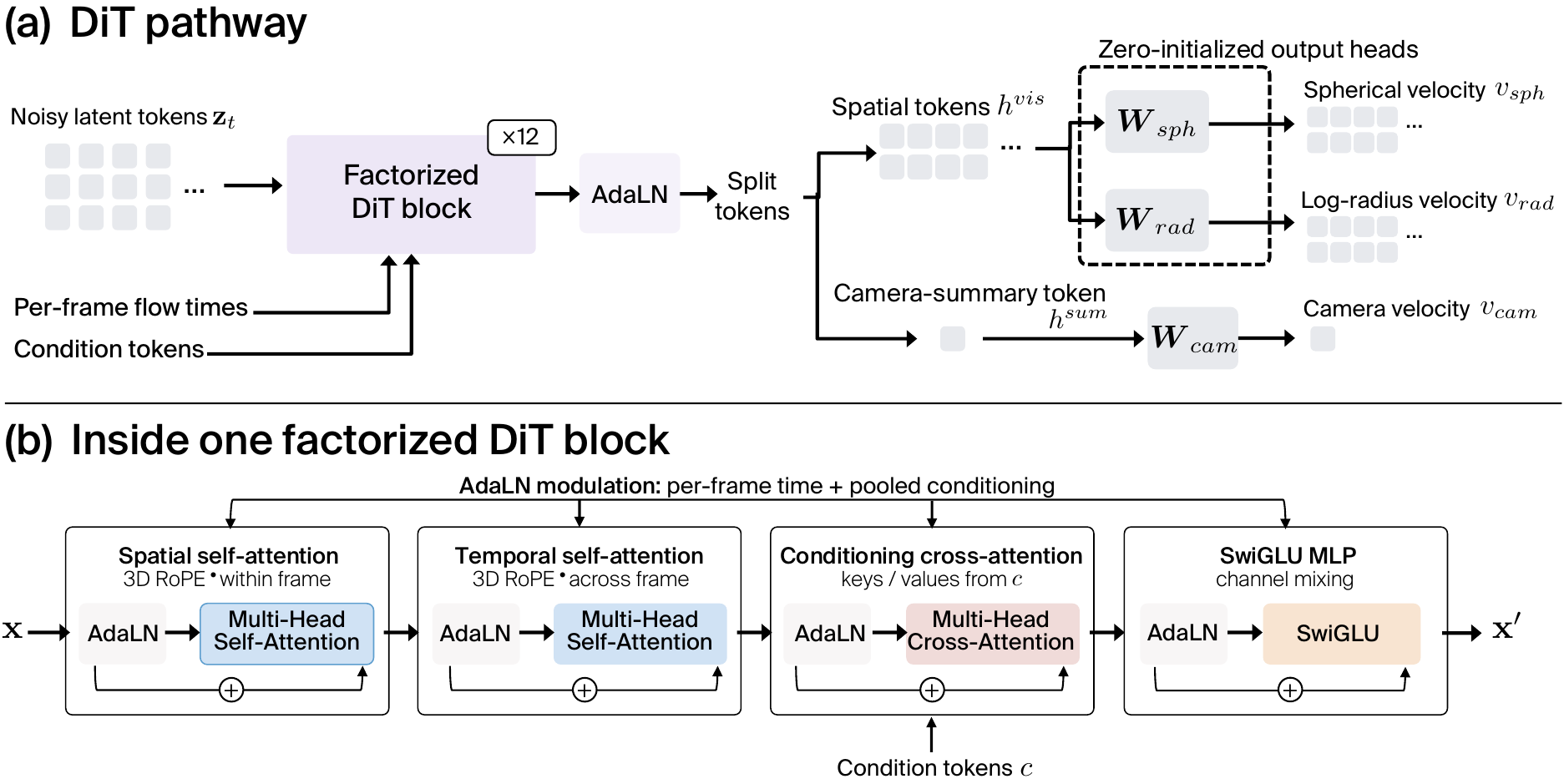}
\end{center}
\caption{\textbf{MIRAGE DiT architecture.}
\textbf{(a)} Noisy latent tokens $z_t$ are processed by $12$ factorized DiT blocks, conditioned on per-frame flow times $t_{1:N}$ and conditioning tokens $c$. A final AdaLN produces a camera-summary token $h^{\mathrm{sum}}_n$ and spatial tokens $h^{\mathrm{vis}}_{n,1:L}$. Zero-initialized output heads map the spatial tokens to spherical and log-radius velocities, $v_\theta^{\mathrm{sph}}$ and $v_\theta^{\mathrm{rad}}$, and the camera-summary token to camera velocity $v_\theta^{\mathrm{cam}}$.
\textbf{(b)} Each factorized block applies, in sequence, spatial self-attention within each frame, temporal self-attention across frames, conditioning cross-attention using keys and values from $c$, and a SwiGLU MLP. Every stage is preceded by AdaLN and followed by a residual addition, and AdaLN is modulated by per-frame flow time and pooled conditioning. Spatial attention uses 2D RoPE, and temporal order comes from a learned per-frame embedding.}
\label{fig:app-dit-arch}
\end{figure}

\paragraph{Input embedding and output heads.} At the input, the direction and log-radius of each patch latent are embedded separately to dimension $D_{\mathrm{DiT}}$ and summed. The summary latent has its own input projection and a learned stream embedding. At the output, three zero-initialized linear heads predict the direction, log-radius, and summary velocities. With zero initialization the network starts by predicting zero velocity, and the velocity field is learned from there. Fig.~\ref{fig:app-dit-arch} shows the full block diagram.

\FloatBarrier
\section{Implementation Details and Hyperparameters}
\label{app:hyperparams}
Tables~\ref{tab:app-hyperparams} and~\ref{tab:rae-hyperparams} summarize the
training and sampling configurations used in our experiments.
Table~\ref{tab:app-hyperparams} reports the hyperparameters of the hybrid VAE,
temporal compressor, fixed-window DiT, and long-sequence DiT, together with
the sampling settings. Unless otherwise noted, these configurations correspond
to Depth Anything V2; the other encoders differ only in encoder-specific
feature dimensions and the exceptions stated in the table.
Table~\ref{tab:rae-hyperparams} gives the corresponding configurations of the
RAE stage-2 baselines. The baselines use the same conditioning streams,
training data, sampling procedure, and effective batch size as \modelname,
so that the comparison primarily reflects the choice of generative
representation and model architecture.

\begin{table}[h]
\centering
\small
\caption{\textbf{Hyperparameters of the four training stages and the sampler, from the Depth Anything V2 configurations.} The other encoders use encoder-specific variants of these configurations. The long-sequence DiT trains on 32 raw frames (8 compressed frames with $R = 4$). Batch sizes are per GPU, on 4 GPUs.}
\label{tab:app-hyperparams}
\setlength{\tabcolsep}{4pt}
\resizebox{\linewidth}{!}{%
\begin{tabular}{lcccc}
\toprule
Hyperparameter & VAE & Compressor & DiT (fixed) & DiT (long-seq) \\
\midrule
\multicolumn{5}{l}{\emph{Model}} \\
Encoder feature layers & \multicolumn{4}{c}{2, 5, 8, 11 of the ViT-B encoder, concatenated per token} \\
Hidden dim & 1024 & 256 & 1152 & 1152 \\
Layers & 12 & 2 & 12 & 12 \\
Heads & 16 & 4 & 16 & 16 \\
Latent dim per token & 128 & 128 & 128 & 128 \\
Sub-spheres ($K \times d$) & $16 \times 8$ & $16 \times 8$ & $16 \times 8$ & $16 \times 8$ \\
Tokens per frame ($L$) & 256 & 256 & 256 & 256 \\
Frames per sample & 4 & 16 & 8 & 32 raw / 8 compressed \\
Compression rate ($R$) & --- & 4 & --- & 4 \\
Self-REPA projection & --- & --- & 3-layer MLP, bottleneck 2048 & 3-layer MLP, bottleneck 2048 \\
\midrule
\multicolumn{5}{l}{\emph{Optimization}} \\
Optimizer & AdamW & AdamW & AdamW & AdamW \\
Learning rate & $2{\times}10^{-4}$ & $5{\times}10^{-4}$ & $1{\times}10^{-4}$ & $1{\times}10^{-4}$ \\
Min LR (cosine) & --- & $1{\times}10^{-6}$ & $1{\times}10^{-6}$ & $1{\times}10^{-6}$ \\
Warmup steps & 5000 & 1000 & 3000 & 3000 \\
Weight decay & 0.05 & 0.01 & 0.01 & 0.01 \\
Max grad norm & 1.0 & 1.0 & 1.0 & 1.0 \\
Per-GPU batch $\times$ accumulation & $12 \times 1$ & $4 \times 1$ & $8 \times 2$ & $8 \times 2$ \\
Training length & 12 epochs & 20k steps & base run, then fine-tuning & long-sequence base run, then fine-tuning \\
Mixed precision & bf16 & bf16 & bf16 & bf16 \\
EMA decay & --- & --- & 0.999 & 0.999 \\
\midrule
\multicolumn{5}{l}{\emph{VAE objective}} \\
Feature reconstruction (MSE $+\,0.25\,\times$ cosine distance) & 1.0 & --- & --- & --- \\
Depth-head consistency & 0.3 & --- & --- & --- \\
Topology / variance / norm & 0.02 / 0.01 / 0.1 & --- & --- & --- \\
KL weight $\beta$ / radius weight $\rho$ / KL ramp steps & $10^{-4}$ / 0.05 / 5000 & --- & --- & --- \\
$\kappa$ init / radius init std & 30 / 0.5 & --- & --- & --- \\
\midrule
\multicolumn{5}{l}{\emph{Compressor objective}} \\
Reconstruction MSE / cosine & --- & 1.0 / 0.5 & --- & --- \\
Direction / radius terms & --- & 1.0 / 1.0 & --- & --- \\
Motion / within-window variance & --- & 10.0 / 5.0 & --- & --- \\
\midrule
\multicolumn{5}{l}{\emph{DiT objective}} \\
Direction / log-radius / summary flow weights & --- & --- & 1 / 1 / 1 & 1 / 1 / 1 \\
Training flow-time distribution & --- & --- & uniform on $[0, 1]$ & uniform on $[0, 1]$ \\
Self-REPA weight / DiT block / layer of $E$ & --- & --- & 0.5 / 5 / last & 0.5 / 5 / last \\
CFG drop probability & --- & --- & 0.35 & 0.35 \\
Flow-time curriculum: $\alpha = 0$ / ramp to $1$ (steps) & --- & --- & 15000 / 15000 & 15000 / 15000 \\
Context probability $p_{\text{ctx}}$: hold / decay (steps) & --- & --- & $0.5$ for 30k / quadratically to $0$ over 40k & $0.5$ for 30k / quadratically to $0$ over 40k \\
Context dropout probability & --- & --- & 0.1 & 0.1 \\
\midrule
\multicolumn{5}{l}{\emph{Sampling}} \\
Euler steps & --- & --- & 50 & 50 \\
CFG scale & --- & --- & 4.0 to 1.0, linear in flow time & 4.0 to 1.0, linear in flow time \\
Rolling context level $t_c$ & --- & --- & --- & 1.0 \\
\bottomrule
\end{tabular}}
\end{table}

\begin{table}[h]
\centering
\small
\caption{\textbf{Hyperparameters of the RAE stage-2 baselines.} Both use the wide-head DiT of \citet{rae} on the raw encoder features, the same three conditioning streams, sampler settings, and effective batch of 64 clips as \modelname. Batch sizes are per GPU, on 4 GPUs.}
\setlength{\tabcolsep}{4pt}
\begin{tabular}{lcc}
\toprule
Hyperparameter & RAE-matched & RAE-XL \\
\midrule
DiT blocks (width 1152, 16 heads) & 14 & 28 \\
Wide head blocks (width 2048, 16 heads) & 2 & 2 \\
Parameters & 623M to 661M & 1.04B to 1.07B \\
Input channels per token & \multicolumn{2}{c}{2048 (DUSt3R), 3072 (DAv2), 8192 (PAGE-4D)} \\
MLP / normalization & \multicolumn{2}{c}{SwiGLU, ratio 4 / RMSNorm} \\
Position encoding & \multicolumn{2}{c}{RoPE and learned position embedding} \\
Optimizer / learning rate & \multicolumn{2}{c}{AdamW / $1{\times}10^{-4}$, cosine to $1{\times}10^{-6}$} \\
Warmup steps / weight decay / max grad norm & \multicolumn{2}{c}{3000 / 0.01 / 1.0} \\
Per-GPU batch $\times$ accumulation & \multicolumn{2}{c}{$2 \times 8$} \\
Training steps & \multicolumn{2}{c}{90k} \\
EMA decay & \multicolumn{2}{c}{0.9995} \\
CFG drop probability & \multicolumn{2}{c}{0.35} \\
\bottomrule
\end{tabular}
\label{tab:rae-hyperparams}
\end{table}

\FloatBarrier
\section{Evaluation Protocol}
\label{app:eval-protocol}

\paragraph{Test clips and conditioning.} All evaluations use the official RealCam-Vid test split, and each table caption states its subset. The fixed-window comparison of Table~\ref{tab:main} uses the first 128 test clips, and the long-form evaluation, the evaluation of decoded geometry, and the ablations use the first 500. Each sample is conditioned on the caption and first frame of one test clip, with a fixed seed per clip. DUSt3R is pairwise, so every DUSt3R model is evaluated on the first frame pair of each clip.

\paragraph{Depth-FVD.} Depth-FVD applies an RGB Kinetics I3D network \citep{i3d} to 16-frame depth videos, colorized with a magma colormap after per-clip normalization to the 1st to 99th percentile. Longer clips are subsampled uniformly to 16 frames, and shorter clips are padded by repeating the last frame.

\paragraph{Depth histograms.} Depth histogram divergences (KL and Wasserstein) are accumulated over all pixels, on log-depth with 128 bins and on absolute depth gradients with 64 bins, with bin edges shared by the generated and reference sets. The histograms use absolute log-depth, so scale errors shift mass between bins.

\paragraph{Point clouds and uncertainty.} For DUSt3R point clouds, we report KL and Wasserstein divergences between the distributions of per-voxel point counts and of per-clip bounding-box volumes (App.~\ref{app:pointcloud}). Uncertainty comes from a paired bootstrap that resamples test clips 2000 times, with the same resampled clips for every model of an encoder (App.~\ref{app:bootstrap}).

\FloatBarrier
\section{VAE Ceiling and Head Precision}
\label{app:vae-ceiling}

The VAE ceiling passes each real clip through the frozen encoder, a deterministic VAE encode and decode, and the frozen heads, without any generation. It bounds what a generator in the \modelname latent space can reach. Table~\ref{tab:app-vae-ceiling} reports it on the first 100 test clips next to the RAE-matched baseline on the same clips, with the heads run in fp32 and in bf16. Depth scale is the median ratio of ceiling to reference depth per clip.

With fp32 heads the ceiling is below the RAE samples on both histogram KL divergences for PAGE-4D and Depth Anything V2, so the hybrid VAE preserves the depth distribution closely despite compressing the features 24 to 64 times. The Depth Anything V2 VAE reduces depth by about 5\%, which accounts for its larger histogram Wasserstein distance. Running the same heads in bf16 changes the depth histograms little in absolute terms but raises the gradient KL by a factor of 5 to 500, because bf16 rounding makes neighbouring depth values equal or places them on a coarse grid. Every other table except Table~\ref{tab:ablations} therefore runs the heads in fp32. The VGGT ablations of Table~\ref{tab:ablations} decode with bf16 heads for every row, so that table reports only depth-FVD and the depth-value histograms.

\begin{table}[h]
\centering
\small
\caption{\textbf{VAE ceiling on the first 100 test clips at the native clip length, against RAE-matched samples on the same clips.} Units match Table~\ref{tab:main}. Histograms use 16{,}384 sampled pixels per clip, which reproduces the full-pixel values to three significant figures. DUSt3R is evaluated on all eight frame pairs here, so no RAE row is shown.}
\label{tab:app-vae-ceiling}
\setlength{\tabcolsep}{4pt}
\begin{tabular}{l l r r r r r}
\toprule
Encoder & Setting & Depth scale & Hist KL & Hist W & Grad KL & Grad W \\
 & & & $(\times 10^{2})$ & $(\times 10^{2})$ & $(\times 10^{3})$ & $(\times 10^{3})$ \\
\midrule
\multirow{3}{*}{PAGE-4D} & VAE ceiling, fp32 heads & 1.000 & 0.05 & 0.14 & 0.56 & 0.32 \\
                         & VAE ceiling, bf16 heads & 1.001 & 0.24 & 0.15 & 2.98 & 0.24 \\
                         & RAE-matched             & 0.989 & 4.08 & 6.51 & 5.53 & 0.75 \\
\midrule
\multirow{3}{*}{DAv2}    & VAE ceiling, fp32 heads & 0.952 & 0.32 & 5.18 & 0.23 & 0.50 \\
                         & VAE ceiling, bf16 heads & 0.952 & 0.57 & 5.22 & 47.63 & 2.72 \\
                         & RAE-matched             & 1.002 & 0.79 & 2.76 & 1.34 & 1.82 \\
\midrule
\multirow{2}{*}{DUSt3R}  & VAE ceiling, fp32 heads & 0.998 & 0.13 & 0.96 & 0.12 & 0.07 \\
                         & VAE ceiling, bf16 heads & 0.996 & 0.15 & 1.00 & 62.10 & 0.40 \\
\bottomrule
\end{tabular}
\end{table}

\FloatBarrier
\section{Bootstrap Intervals for the Main Comparison}
\label{app:bootstrap}

Each metric in Table~\ref{tab:main} is recomputed from per-clip statistics: I3D features for depth-FVD, and per-clip histogram counts on the bin edges of the full evaluation for the histogram divergences. These reproduce the reported values exactly. We then resample the 128 test clips with replacement 2000 times. Every model of an encoder uses the same resampled clips, and so does its reference set, so the comparison is paired. The histogram bin edges stay fixed across resamples. Resampling with replacement duplicates clips, which biases FVD and plug-in KL estimates upward, so Table~\ref{tab:app-bootstrap} reports the ratio of \modelname to each baseline, in which this bias largely cancels, with its 2.5th and 97.5th percentiles.

\begin{table}[h]
\centering
\small
\caption{\textbf{Paired bootstrap over the 128 test clips of Table~\ref{tab:main} (2000 resamples).} Each entry is the ratio of the \modelname metric to the baseline metric, with the 95\% interval in brackets. Values below 1 favor \modelname. Bold marks intervals that exclude 1.}
\label{tab:app-bootstrap}
\setlength{\tabcolsep}{3pt}
\resizebox{\linewidth}{!}{%
\begin{tabular}{l l c c c c c}
\toprule
Encoder & Baseline & Depth-FVD & Hist KL & Hist W & Grad KL & Grad W \\
\midrule
\multirow{2}{*}{PAGE-4D} & RAE-XL      & 1.043 [0.961, 1.163] & 0.991 [0.592, 1.706] & 0.755 [0.515, 1.196] & \textbf{0.255 [0.087, 0.812]} & \textbf{0.329 [0.199, 0.610]} \\
                         & RAE-matched & 1.028 [0.947, 1.141] & 1.104 [0.633, 1.881] & 0.840 [0.545, 1.332] & \textbf{0.241 [0.082, 0.823]} & \textbf{0.339 [0.198, 0.643]} \\
\midrule
\multirow{2}{*}{DAv2}    & RAE-XL      & 1.024 [0.967, 1.091] & 1.437 [0.613, 2.389] & 2.183 [0.728, 3.184] & \textbf{0.385 [0.205, 0.934]} & \textbf{0.405 [0.247, 0.664]} \\
                         & RAE-matched & \textbf{1.062 [1.005, 1.126]} & 1.482 [0.724, 2.394] & \textbf{2.150 [1.025, 3.053]} & 0.599 [0.319, 1.297] & \textbf{0.569 [0.346, 0.961]} \\
\midrule
DUSt3R                   & RAE-matched & 1.013 [0.926, 1.100] & 0.628 [0.465, 1.419] & 0.473 [0.312, 1.408] & 0.190 [0.108, 2.145] & 0.291 [0.166, 2.600] \\
\bottomrule
\end{tabular}}
\end{table}

\FloatBarrier
\section{Geometric Evaluation Metrics}
\label{app:geo-metrics}

For VGGT and PAGE-4D, whose heads predict depth, cameras, and point maps, Table~\ref{tab:geo} compares the decoded geometry of each generated clip with the real clip it is conditioned on. First-frame AbsRel and $\delta_1$ compare generated and real first-frame depth after median alignment and measure adherence to the image condition. Cross-head error compares depth unprojected with the camera head's prediction against the world points of the point-map head. Reprojection error warps frame $t$ into frame $t+k$, $k \in \{1, 4\}$, with its depth and camera and compares the result with the depth of frame $t+k$. Both errors are relative to depth and are also reported on real clips, which gives the floor of the heads themselves. Rotation error and Sim(3)-aligned ATE, normalized by path length, compare the camera head's trajectory with its trajectory on the real clip, although other trajectories are also valid under caption and first-frame conditioning. Motion is the log ratio of the mean relative frame-to-frame depth change of a generated clip to that of its real clip. A clip is near-static when its depth change falls below the 10th percentile of the real clips, so 10\% of real clips are near-static by construction. For long rollouts, the boundary ratio divides the mean depth change across window boundaries by the mean change within windows. Text adherence uses CLIP~\citep{clip} for RGB and CLAP~\citep{laion_clap} for audio.

\begin{table}[h]
    \centering
    \footnotesize
    \caption{\textbf{Geometric evaluation, first 500 test clips, fixed 8-frame window.} Errors are relative to depth, ATE to path length. Motion is the log ratio of generated to real depth change.}
    \label{tab:geo}
    \setlength{\tabcolsep}{3pt}
    \resizebox{\linewidth}{!}{%
    \begin{tabular}{l l r r c r r r r r}
    \toprule
    Encoder & Clips & FF AbsRel & FF $\delta_1$ & Cross-head & Reproj.\ $k{=}1$ & Reproj.\ $k{=}4$ & Motion & Rot.\ (\textdegree) & ATE \\
    \midrule
    \multirow{2}{*}{VGGT}    & Generated & 0.309 & 0.593 & 0.280 [0.274, 0.288] & 0.021 & 0.068 & 0.58 & 3.63 & 0.134 \\
                             & Real      & --    & --   & 0.276 [0.269, 0.283] & 0.014 & 0.035 & --   & --   & --    \\
    \midrule
    \multirow{2}{*}{PAGE-4D} & Generated & 0.385 & 0.541 & 0.230 [0.226, 0.235] & 0.036 & 0.087 & 1.01 & 6.37 & 0.126 \\
                             & Real      & --    & --   & 0.215 [0.210, 0.220] & 0.012 & 0.029 & --   & --   & --    \\
    \bottomrule
    \end{tabular}}
\end{table}

\FloatBarrier
\section{Point-Cloud Geometry}
\label{app:pointcloud}

DUSt3R outputs 3D points, which allows a direct comparison of generated scene geometry. The head predicts the points of both views in the coordinate frame of the first view, and we merge them into one cloud per clip without rescaling or confidence filtering. Voxels are the cells of a fixed grid with side 0.05 anchored at the origin, and the density distribution pools the point counts of all occupied voxels over all clips. The bounding-box volume is the product of the axis-aligned extents of each merged cloud. Table~\ref{tab:geometry} reports the voxel-density and bounding-box volume divergences of the point clouds on the first frame pair. \modelname matches the distribution of point density more closely than RAE-matched, with a density KL of 0.0007 against 0.0021, and has a slightly lower volume KL, but a larger volume Wasserstein distance (0.75 against 0.17).

\begin{table}[h]
    \centering
    \small
    \caption{\textbf{Point-cloud geometry for DUSt3R on the first frame pair of the first 128 test clips.} Density compares distributions of per-voxel point counts (voxel size 0.05). Volume compares distributions of per-clip bounding-box volumes. Lower is better throughout.}
    \label{tab:geometry}
    \begin{tabular}{l r r r r}
    \toprule
    Model & Density KL & Density W & Volume KL & Volume W \\
    \midrule
    RAE-matched & 0.0021 & 5.85 & 0.323 & \textbf{0.168} \\
    \modelname  & \textbf{0.0007} & \textbf{3.31} & \textbf{0.305} & 0.753 \\
    \bottomrule
    \end{tabular}
\end{table}

\FloatBarrier
\section{Rolling against Independent Sampling}
\label{app:rolling}

To isolate history conditioning from differences in model quality, Table~\ref{tab:rolling} compares two samplers of the same fixed-window VGGT model, without camera conditioning, on the first 128 test clips: rolling generation with per-frame flow times, and independently generated 8-frame windows from the same caption and first frame. Independent windows produce about ten times larger depth changes across window boundaries than within windows, and rolling brings this ratio to 1.0 at both 64 and 128 frames. Rolling also lowers full-rollout depth-FVD from 12.10 to 9.74 at 64 frames and from 13.36 to 9.50 at 128 frames, without access to the reference camera trajectory. None of the rollouts is near-static at either length, and the generated clips show substantial temporal depth change (log motion ratio 0.42 [0.24, 0.60] relative to real clips). These results establish the benefit of history conditioning beyond the training window. They do not establish robust generation at arbitrary lengths or resolve the depth-scale bias of Table~\ref{tab:longform}.

\begin{table}[h]
    \centering
    \footnotesize
    \caption{\textbf{Rolling against independent sampling of the same fixed-window VGGT model on the first 128 test clips.} The boundary ratio divides the mean depth change across 8-frame window boundaries by the mean change within windows, with 95\% bootstrap intervals. Near-static clips have less depth change than 90\% of real clips.}
    \label{tab:rolling}
    \setlength{\tabcolsep}{4pt}
    \begin{tabular}{r l r c r}
    \toprule
    Frames & Sampler & Depth-FVD $\downarrow$ & Boundary / within-window change & Near-static clips \\
    \midrule
    \multirow{2}{*}{64}  & Rolling (ours)      & \textbf{9.74}  & \textbf{0.99} [0.95, 1.03] & 0\% \\
                         & Independent windows & 12.10          & 10.07 [9.18, 10.97]        & 0\% \\
    \midrule
    \multirow{2}{*}{128} & Rolling (ours)      & \textbf{9.50}  & \textbf{1.00} [0.97, 1.04] & 0\% \\
                         & Independent windows & 13.36          & 10.13 [9.28, 11.00]        & 0\% \\
    \bottomrule
    \end{tabular}
\end{table}

\FloatBarrier
\section{Flow Geometry and Geometric Consistency}
\label{app:flow-consistency}

Table~\ref{tab:flow-consistency} applies the geometric evaluation of App.~\ref{app:geo-metrics} to the two hybrid-latent models of Table~\ref{tab:geom-ablation}, which differ only in the flow. Both follow the 70k-step schedule of the VGGT ablations and are evaluated on the first 500 test clips, so their values differ from those of the VGGT model in Table~\ref{tab:geo}. Straight-line flow gives lower errors than manifold flow on every consistency metric.

Part of this difference reflects the amount of motion. On real clips, a log-log fit of error against frame-to-frame depth change has slope 0.79 for reprojection at $k = 1$ and 0.92 at $k = 4$, so reprojection error grows almost in proportion to motion, while cross-head error barely depends on it (slope 0.08). The straight-line model generates less motion than the real clips and the manifold model more, and the mean reprojection errors of the straight-line model lie below those of the real clips themselves.

Table~\ref{tab:flow-matched} therefore compares the two flows with motion held fixed, in two ways. The first restricts the paired comparison to the 45 clips on which the depth change of the two models differs by less than 0.1 in log ratio, about 10\%. The second subtracts from the error of each generated clip the error of real clips with the same motion, as predicted by the log-log fit on the real clips. With motion held fixed, the straight-line advantage shrinks from 0.007 to 0.003-0.004 at $k = 1$ and from 0.020 to 0.007-0.009 at $k = 4$, and the difference in camera rotation error is no longer significant. The cross-head, reprojection, and first-frame differences remain significant.

The trade-off between the two flows therefore extends to geometric consistency. Straight-line flow gives lower depth-FVD and lower consistency errors, while manifold flow gives better depth-gradient statistics and avoids near-static collapse. With straight-line flow, the reprojection error of the hybrid latent is indistinguishable from that of real clips with the same motion at both offsets, and its cross-head error lies below the real-clip level, so the hybrid latent supports multi-view consistency at the level of real clips.

\begin{table}[h]
    \centering
    \footnotesize
    \caption{\textbf{Geometric consistency of the two flows on the hybrid VGGT latent, first 500 test clips, fixed 8-frame window, after 70k training steps.} Metrics follow App.~\ref{app:geo-metrics}, with 95\% bootstrap intervals over clips. Motion is the log ratio of generated to real depth change. Excess over real subtracts from each clip the error predicted for real clips with the same motion by a log-log fit on the real clips. Lower is better for all errors, and the best generated value per row is in bold.}
    \label{tab:flow-consistency}
    \setlength{\tabcolsep}{5pt}
    \begin{tabular}{l c c c}
    \toprule
    Metric & Manifold (ours) & Straight-line & Real clips \\
    \midrule
    Motion (log ratio)      & 0.24 [0.16, 0.33]    & $-$0.13 [$-$0.21, $-$0.05]    & 0 \\
    Near-static clips       & 2.2\%                & 20.2\%                        & 10.0\% \\
    Cross-head              & 0.287 [0.284, 0.291] & \textbf{0.249} [0.246, 0.253] & 0.276 [0.269, 0.283] \\
    Reprojection, $k{=}1$   & 0.018 [0.016, 0.021] & \textbf{0.011} [0.010, 0.012] & 0.014 [0.012, 0.016] \\
    Reprojection, $k{=}4$   & 0.050 [0.043, 0.057] & \textbf{0.030} [0.027, 0.034] & 0.035 [0.030, 0.041] \\
    First-frame AbsRel      & 0.360 [0.329, 0.394] & \textbf{0.280} [0.259, 0.303] & -- \\
    Camera rotation (\textdegree) & 3.58 [3.22, 4.00] & \textbf{2.76} [2.45, 3.09] & -- \\
    \midrule
    \multicolumn{4}{l}{\emph{Excess over real clips with the same motion}} \\
    Cross-head              & 0.018 [0.014, 0.022] & \textbf{$-$0.012} [$-$0.016, $-$0.008] & 0 \\
    Reprojection, $k{=}1$   & 0.004 [0.003, 0.005] & \textbf{0.000} [$-$0.000, 0.001]       & 0 \\
    Reprojection, $k{=}4$   & 0.008 [0.005, 0.012] & \textbf{0.001} [$-$0.001, 0.003]       & 0 \\
    \bottomrule
    \end{tabular}
\end{table}

\begin{table}[h]
    \centering
    \footnotesize
    \caption{\textbf{Straight-line minus manifold flow on the hybrid VGGT latent, with and without motion held fixed.} Negative values favor straight-line flow. Equal motion keeps the 45 clips on which the depth change of the two models differs by less than 0.1 in log ratio. Excess over real compares the two excess errors of Table~\ref{tab:flow-consistency}. Brackets are 95\% paired bootstrap intervals over clips.}
    \label{tab:flow-matched}
    \setlength{\tabcolsep}{5pt}
    \begin{tabular}{l c c c}
    \toprule
    Metric & All clips (500) & Equal motion (45) & Excess over real (500) \\
    \midrule
    Cross-head            & $-$0.038 [$-$0.041, $-$0.035] & $-$0.031 [$-$0.038, $-$0.023] & $-$0.030 [$-$0.033, $-$0.028] \\
    Reprojection, $k{=}1$ & $-$0.007 [$-$0.009, $-$0.005] & $-$0.004 [$-$0.007, $-$0.002] & $-$0.003 [$-$0.005, $-$0.002] \\
    Reprojection, $k{=}4$ & $-$0.020 [$-$0.026, $-$0.014] & $-$0.009 [$-$0.019, $-$0.001] & $-$0.007 [$-$0.011, $-$0.004] \\
    First-frame AbsRel    & $-$0.080 [$-$0.107, $-$0.061] & $-$0.040 [$-$0.066, $-$0.012] & -- \\
    Camera rotation (\textdegree) & $-$0.82 [$-$1.05, $-$0.62] & $-$0.32 [$-$0.82, 0.19] & -- \\
    \bottomrule
    \end{tabular}
\end{table}

\FloatBarrier
\section{Audio Experiments}
\label{app:audio}
\begin{figure}[t]
    \centering
    \includegraphics[width=\linewidth]{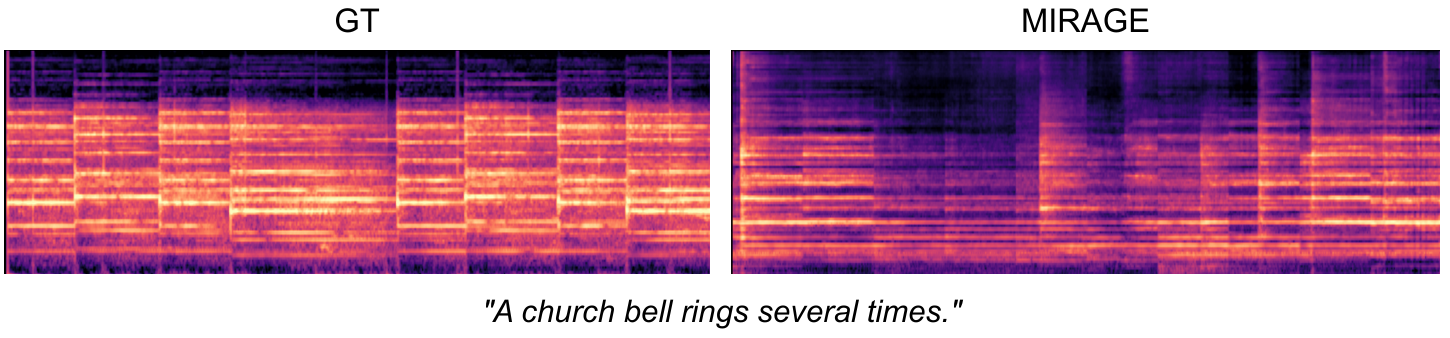}
    \caption{\textbf{Qualitative audio generation result.} Spectrograms of ground-truth (GT) and \modelname-generated audio, side by side.}
    \label{fig:audio_generation}
\end{figure}

For audio, the Dasheng tokenizer \citep{dasheng} serves as the encoder and its decoder as the task head. The DiT uses the same architecture, losses, and training length as the vision models, and is conditioned only on the two text encoders, without a first-frame reference. We evaluate on 883 held-out AudioCaps clips~\citep{audiocaps} at successive stages of the pipeline, which separates the effects of the pretrained audio representation, latent compression, and generative modeling (Table~\ref{tab:app-audio}). The CLAP score is the cosine similarity between the CLAP~\citep{laion_clap} embeddings of a clip and its caption, and FAD~\citep{fad} is computed on the same CLAP audio embeddings against the real recordings. Generated audio reaches a CLAP score of 0.455, against 0.527 for the VAE reconstruction and 0.583 for real recordings. The hybrid latent and flow formulation thus supports audio generation, and the comparison with the reconstruction identifies the remaining quality gap introduced by generative modeling. Fig.~\ref{fig:audio_generation} shows an example spectrogram.

\begin{table}[t]
\centering
\small
\caption{\textbf{Audio generation and reconstruction quality on 883 held-out AudioCaps clips.}}
\label{tab:app-audio}
\begin{tabular}{l r r}
\toprule
Audio & CLAP score $\uparrow$ & FAD to real (CLAP embeddings) $\downarrow$ \\
\midrule
Real recordings                  & 0.583 & -- \\
Dasheng encoder and decoder only & 0.571 & -- \\
Round trip through our VAE       & 0.527 & 2.16 \\
\modelname generated             & 0.455 & 6.56 \\
\bottomrule
\end{tabular}
\end{table}

\FloatBarrier
\section{Qualitative Results}
\label{app:qualitative}
\begin{figure}[t]
\begin{center}
\includegraphics[width=0.8\linewidth]{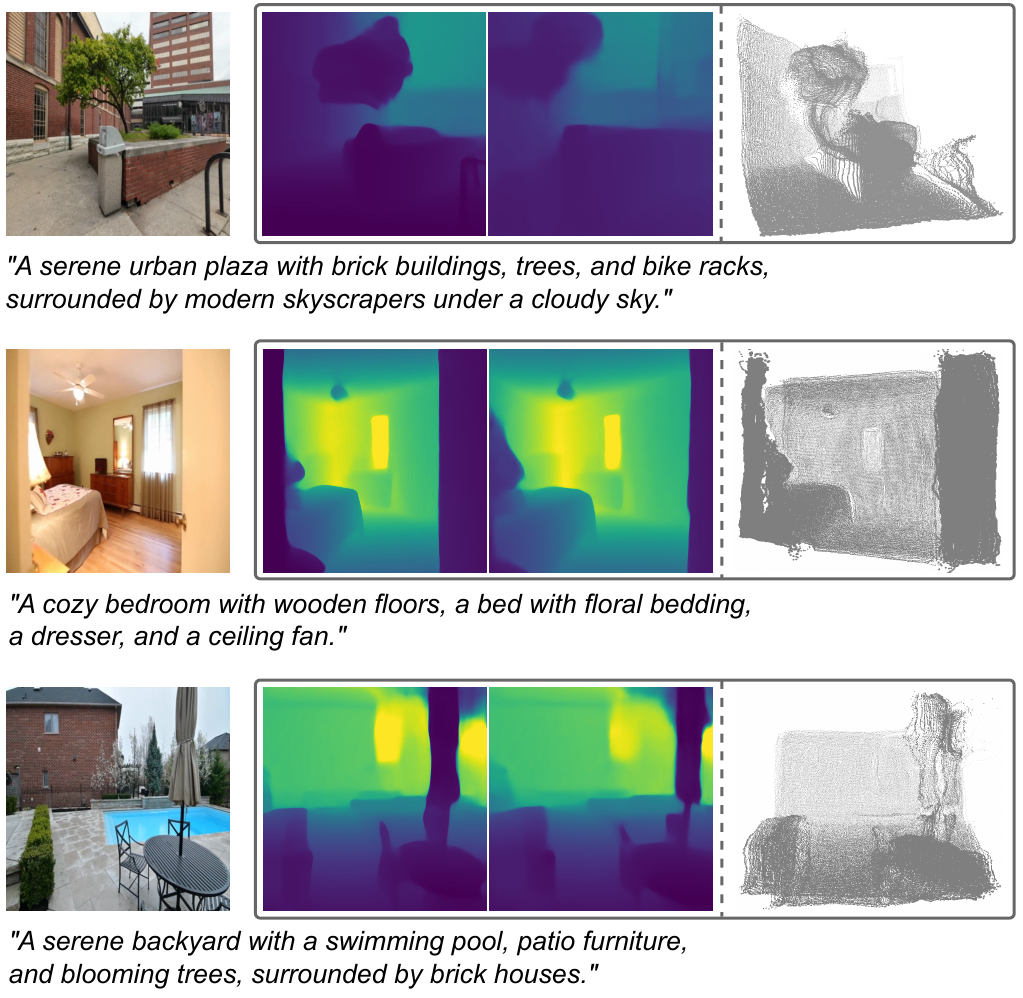}
\end{center}
\caption{\textbf{Qualitative samples with DUSt3R.} Each row shows the conditioning input frame, depth predictions decoded from the \modelname-generated DUSt3R feature pair, and the corresponding 3D point cloud reconstructed in the shared coordinate frame. The text prompt used for conditioning is shown below each example.}
\label{fig:temp1}
\end{figure}

\begin{figure}[t]
\begin{center}
\includegraphics[width=\linewidth]{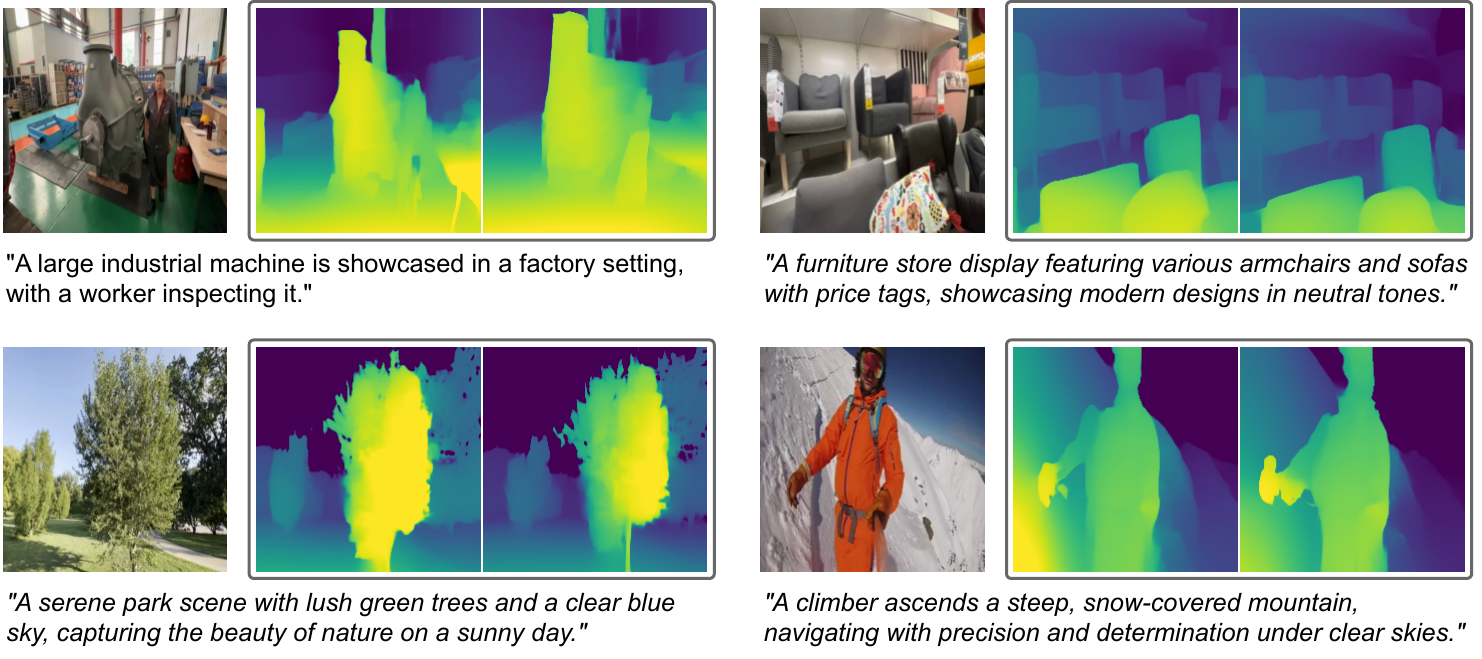}
\end{center}
\caption{\textbf{Qualitative fixed-length samples with Depth Anything V2.} Each example shows an input image and its corresponding text prompt, followed by the 1st and 8th generated depth maps from an 8-frame generation.}
\label{fig:dav2_fixed}
\end{figure}

\begin{figure}[t]
\begin{center}
\includegraphics[width=\linewidth]{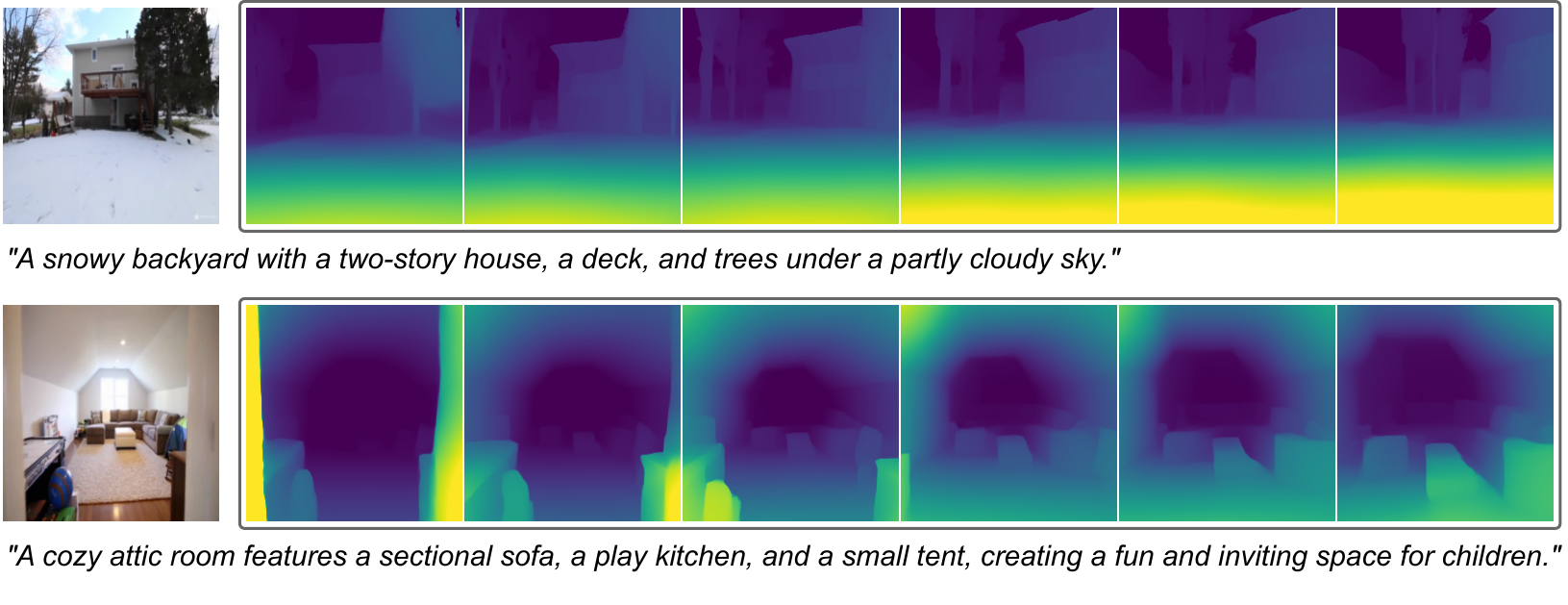}
\end{center}
\caption{\textbf{Qualitative long-sequence samples with Depth Anything V2.} Each row shows an input image and its corresponding text prompt, followed by selected generated depth maps from a 64-frame generation.}
\label{fig:dav2_long}
\end{figure}

\begin{figure}[t]
\begin{center}
\includegraphics[width=\linewidth]{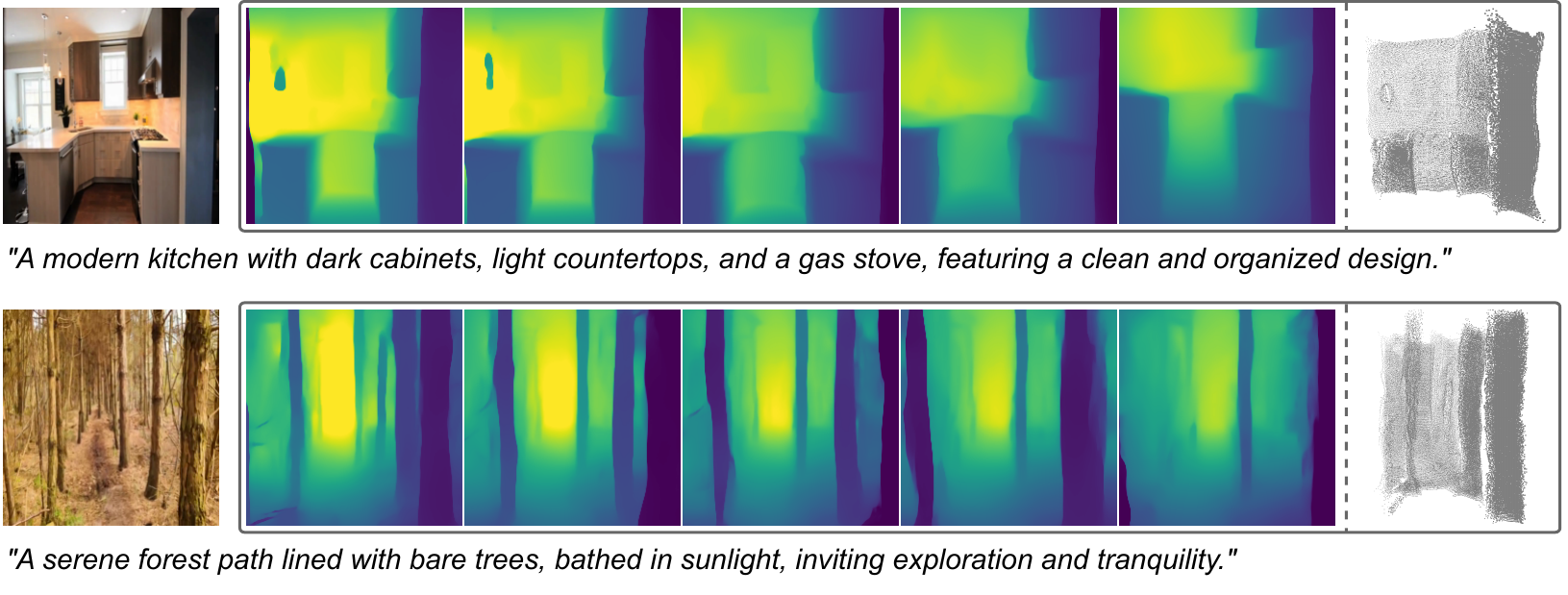}
\end{center}
\caption{\textbf{Qualitative samples with PAGE-4D.} Each row shows the conditioning input frame, representative depth maps decoded from the \modelname-generated PAGE-4D feature sequence, and the corresponding 3D geometry visualized as a point cloud. The text prompt used for conditioning is shown below each example.}
\label{fig:temp4}
\end{figure}

Fig.~\ref{fig:temp5} in the main text and Figs.~\ref{fig:temp1}--\ref{fig:temp4} show qualitative generations across the four pretrained geometric encoders used in our experiments. The examples illustrate two properties of \modelname. First, generated features remain interpretable by the frozen heads of different encoders: DUSt3R, PAGE-4D, and VGGT decode them into structured depth and 3D geometry, while Depth Anything V2 produces spatially coherent depth maps. Second, the generated representations retain temporal structure. The fixed-window Depth Anything V2 examples in Fig.~\ref{fig:dav2_fixed} show the evolution of depth within the training horizon, while Fig.~\ref{fig:dav2_long} shows selected frames from 64-frame rollouts, demonstrating that the rolling formulation can extend this behavior beyond the DiT's fixed context window. The project page (\url{\projecturl}) contains playable videos of generated samples, each shown next to the output of the same frozen encoder and heads on the real clip.

The multi-head examples further illustrate the main motivation for generating in task-aware feature space. For DUSt3R (Fig.~\ref{fig:temp1}), PAGE-4D (Fig.~\ref{fig:temp4}), and VGGT (Fig.~\ref{fig:temp5}), the depth and 3D outputs are obtained from the same generated encoder representation rather than from separately trained generators. Across the shown indoor and outdoor scenes, the frozen heads recover broadly consistent scene layout and geometry from these generated features.

\FloatBarrier
\section{Failure Cases}
\label{app:failure-cases}
\begin{figure*}[h]
    \centering

    \begin{tabular}{@{}c@{\hspace{0.6cm}}c@{}}
        \includegraphics[height=5.6cm]{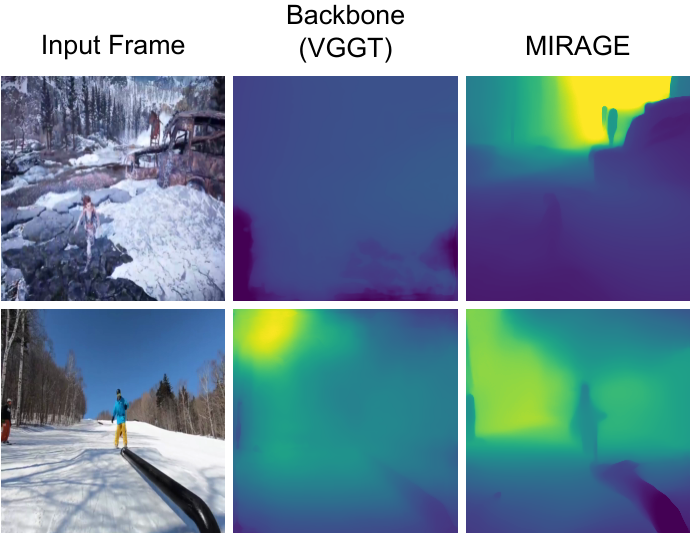} &
        \includegraphics[height=5.355cm]{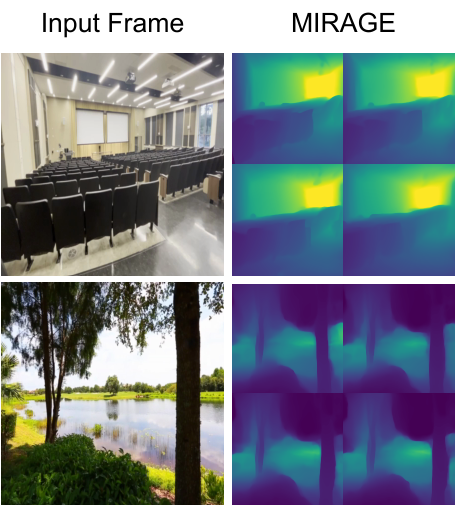}
        \\[-1mm]
        \textbf{(a)} & \textbf{(b)}
    \end{tabular}

    \caption{
        \textbf{Failure cases of our model.}
        \textbf{(a)} For challenging conditioning inputs where the frozen ViT backbone produces degraded geometric estimates, the generated outputs are also of reduced quality, reflecting limitations of the backbone representation and downstream task head. 
        \textbf{(b)} For geometrically challenging scenes, the DiT can fail to capture temporal evolution, yielding nearly static generation. The 1st, 16th, 32nd, and 48th generated depth maps are shown in both instances.
    }
    \label{fig:failure_cases}
\end{figure*}

Fig.~\ref{fig:failure_cases} illustrates two recurring limitations. When the frozen encoder or its task heads produce unreliable geometry for the conditioning input, \modelname inherits this limitation and the generated geometry also degrades. In other cases, particularly for geometrically difficult scenes, the long-form model can underrepresent temporal change and produce nearly static depth sequences. These examples reflect the two main sources of error in the current framework: limitations of the pretrained representation being modeled and imperfect temporal dynamics during rolling generation.

\section{Limitations and Future Work}
\label{app:limitations}
Our method relies heavily on the strength of the underlying encoder and task heads. These task heads yield an upper bound on the performance of our model, and our method has no way to overcome this issue currently. A possible future direction is exploring whether these task heads can be fine-tuned in some way based on MIRAGE's performance to yield better results.

Additionally, while we explored basic ways of extending to long sequence generation, this is a topic that has been heavily explored recently with many new techniques, which could allow for much longer sequences to be generated reasonably. We will explore this in more detail for the future.

Finally, some of the tasks we explored, such as depth, do not have much of a literature around it to measure generative performance. Thus, our method of evaluating the depth generations may not be optimal.

\end{document}